\documentclass{article} % For LaTeX2e
\usepackage{iclr2027_conference,times}

\usepackage{amsmath,amsfonts,bm}

\def\eqref#1{equation~\ref{#1}}
\def\1{\bm{1}}

\DeclareMathAlphabet{\mathsfit}{\encodingdefault}{\sfdefault}{m}{sl}
\SetMathAlphabet{\mathsfit}{bold}{\encodingdefault}{\sfdefault}{bx}{n}

\usepackage{hyperref}
\usepackage{array}
\usepackage{tabularx}
\usepackage{placeins}
\usepackage[table,x11names]{xcolor}
\usepackage[utf8]{inputenc}
\usepackage[T1]{fontenc}
\usepackage{url}
\usepackage{booktabs}
\usepackage{amsfonts}
\usepackage{amsmath}
\usepackage{amssymb}
\usepackage{amsthm}
\usepackage{bm}
\usepackage{nicefrac}
\usepackage{wrapfig}
\usepackage{microtype}
\usepackage{graphicx}
\usepackage{caption}
\usepackage{algorithm}
\usepackage{algorithmic}
\usepackage{multirow}
\usepackage[most]{tcolorbox}
\usepackage{enumerate}
\usepackage{pifont}
\usepackage{fontawesome5}
\usepackage{enumitem}
\usepackage{marvosym}
\usepackage{graphicx} 
\usepackage{hyperref}
\usepackage{url}
\usepackage{multirow}
\usepackage{soul}
\usepackage{multicol}
\theoremstyle{remark}

 \definecolor{CCDblue}{RGB}{239,245,252}

\title{Contextual Credit Diffusion for LLM Post-training\vspace{0.6em}}

\author{
\normalfont
\begin{tabular}{@{}c@{}}
\textbf{Wenze Lin\textsuperscript{1,*,$\dagger$},
Xitai Jiang\textsuperscript{1,*},
Jiale Zhao\textsuperscript{2,*},
Qianli Ma\textsuperscript{1},
Jiyuan Long\textsuperscript{1},
Fukang Wen\textsuperscript{1}} \\
\textbf{Yining Li\textsuperscript{1},
Hui Wu\textsuperscript{1},
Liyuan Chen\textsuperscript{3},
Shuoling Liu\textsuperscript{3},
Jiangpeng Yan\textsuperscript{3},
Gao Huang\textsuperscript{1,\faEnvelope[regular]}} \\
\\[-0.3em]
\textsuperscript{1}Tsinghua University
\enspace
\textsuperscript{2}Beihang University
\enspace
\textsuperscript{3}E Fund Management Co., Ltd.
\end{tabular}
}

\iclrfinalcopy
\begin{document}

\maketitle

\begingroup
\renewcommand{\thefootnote}{}
\footnotetext{%
\noindent
\hspace*{-1.8em}%
\begin{tabular}{@{}l@{}}
\textsuperscript{*}Equal contribution.
\quad
\textsuperscript{$\dagger$}Project lead.
\quad
\textsuperscript{\faEnvelope[regular]}Corresponding author. \\
\enspace Correspondence to:
\texttt{linwz25@mails.tsinghua.edu.cn},
\texttt{gaohuang@tsinghua.edu.cn}.
\end{tabular}
}
\endgroup

\begin{abstract}
LLM post-training has long relied on a single objective at each position: optimizing a weighted log-likelihood of a single reference token in the vocabulary. This reference token is either the sampled action in RL methods such as PPO and GRPO, or the ground-truth label in SFT. The loss can be written in the unified form
$\mathcal{L} = -\mathbb{E}_t \left[ w_t \cdot \log \pi_\theta(a_t^{\text{ref}} \mid s_t) \right]$,
where \( w_t \) is an advantage in RL methods or a constant in SFT. 
However, solving a reasoning problem often admits multiple valid paths that all lead to the correct answer, yet the forced-reference objective locks the model onto a single path at each step and penalizes alternative tokens in the vocabulary that could also lead to a valid answer. We propose \textbf{Contextual Credit Diffusion (CCD)}. CCD diffuses the reference token’s credit across the vocabulary according to their contextual interchangeability, measured by the logit difference in the model’s next-token distribution under the current context, replacing the single-reference constraint with a dense reward. \textbf{This offers a potential solution to both the credit assignment problem in RL and the one-hot label problem in SFT.} CCD consistently outperforms RL and SFT baselines on six reasoning benchmarks, achieving significant gains.  
Furthermore, a token-replacement experiment shows that replacing the reference token with candidate tokens whose  diffused credit is high yields the same final answer in most cases, confirming that the reward captures contextual interchangeability and identifies alternative valid paths.
\end{abstract}

\section{Introduction}\label{sec:introduction}

LLM's post-training has historically followed two main paradigms. Reinforcement learning methods like PPO~\citep{schulman2017proximal} and GRPO~\citep{DeepSeekR1,DeepSeekMath} sample an action from the model's own policy and optimize its advantage-weighted log-likelihood, where a positive advantage increases the action's probability and a negative advantage decreases it. Supervised fine-tuning (SFT) forces the model to maximize the log-likelihood of a ground-truth label token at each position. Despite their apparent differences, these paradigms share a common mathematical structure: both optimize the log-probability of a single forced reference token---the sampled action in RL, the label in SFT. Both objectives provide direct training credit to a single reference token. However, when an LLM predicts the next token, it outputs a probability over the entire vocabulary. Although other tokens in the vocabulary are affected through softmax normalization, the training objectives never explicitly distinguish them.

For reasoning tasks, this single-reference rigidity may become harmful. Solving a math problem or tracing a logical chain often admits multiple valid paths that all lead to the correct answer. A model might write ``x = 3'', ``the answer is 3'', or ``the value of x is 3''---all semantically equivalent. Yet the forced-reference objectives penalize all other non-reference tokens in the vocabulary, while some of them could also lead to a valid answer.

Recent work has attempted to address this limitation in SFT from policy gradient perspectives. Dynamic Fine-Tuning (DFT)~\citep{wu2025generalization} modifies the standard cross-entropy objective by multiplying it with a correction term derived from the model's own output probability. One-Token Rollout (OTR)~\citep{ming2025one} instead rolls out candidate tokens from the current policy and directly optimizes a token-level RL objective. However, although they assign rewards to non-reference tokens in the vocabulary, they treat every token identically: DFT gives 0 to all non-reference tokens, and OTR gives them a negative constant. Such uniform treatment is clearly flawed: non-reference tokens should not be valued equally. If the reference token is "0", then "zero'', which is semantically related, should receive a higher reward than an unrelated token such as "apple".  Yet existing methods fail to distinguish them, discarding the fine-grained semantic information that reasoning tasks depend on.

\begin{figure}[t]
\centering
\begin{minipage}{0.55\textwidth}
    \centering
    \includegraphics[width=\textwidth]{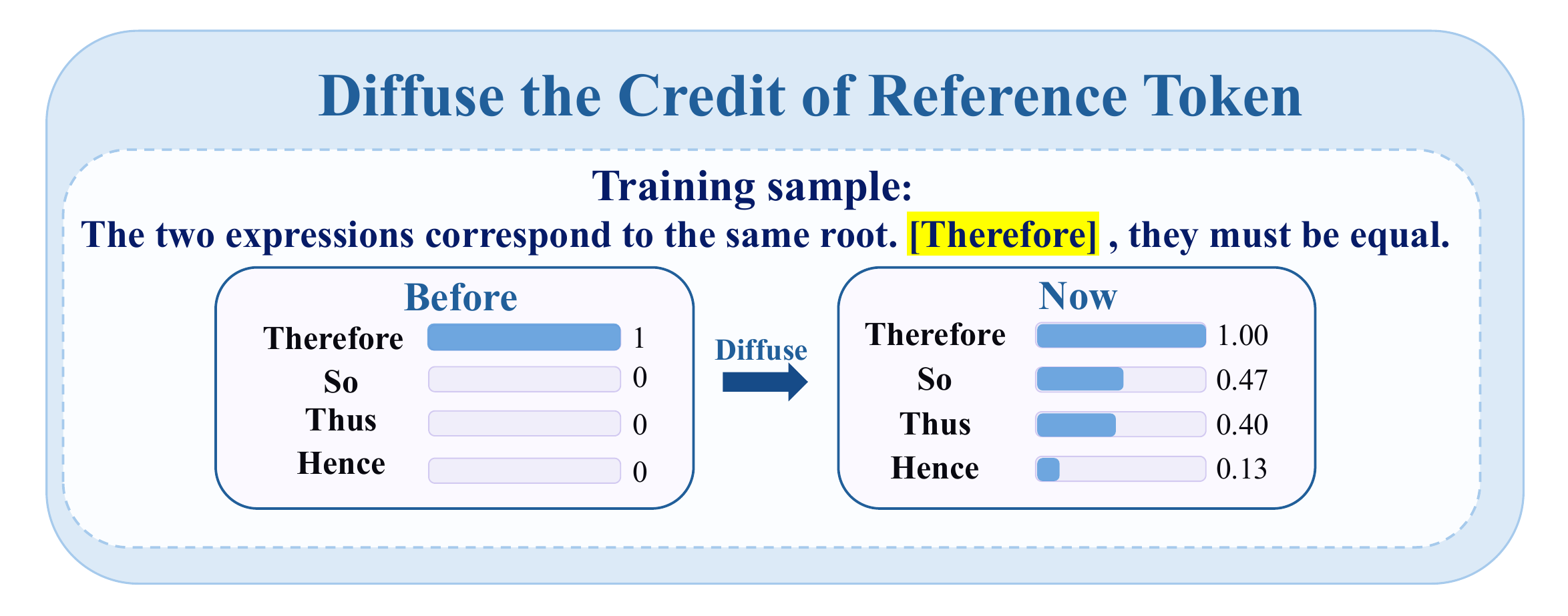}
    \caption{From single-token credit to context-aware dense rewards. CCD diffuses the credit of the reference token to other candidates.}
    \label{fig:overview}
\end{minipage}
\hfill
\begin{minipage}{0.43\textwidth}
    \centering
    \includegraphics[width=\textwidth]{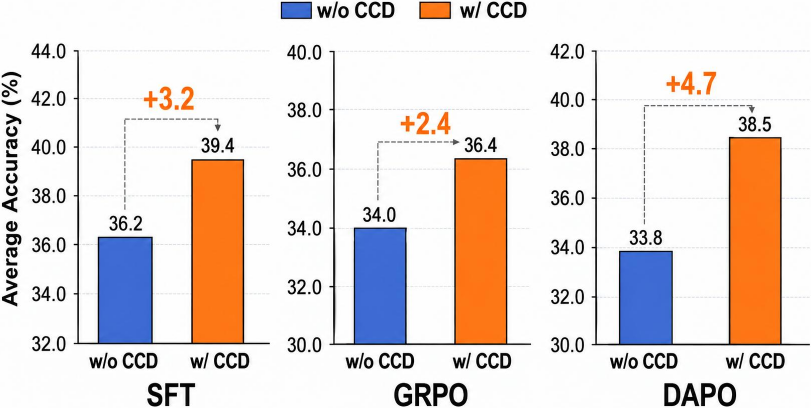}
    \caption{Average accuracy with and without CCD on Qwen3-8B-Base under SFT, GRPO, and DAPO. }
    \label{fig:comparison}
\end{minipage}
\end{figure}
%Instead of assigning explicit credit only to a single reference token, CCD assigns a dense reward to the other tokens in the vocabulary based on their contextual proximity to the reference.
In the RL setting, a prominent line of work addresses this problem through On-Policy Distillation (OPD)~\citep{agarwal2024policy,song2026survey}. OPD leverages a stronger teacher model to provide dense, token-level supervision on data generated by the student model's own policy. While effective, this approach relies critically on an additional teacher model, which significantly increases training overhead and deployment complexity.

% We propose \textbf{Contextual Proximity Learning (CCD)}. Instead of assigning identical rewards to all non-reference tokens, CCD computes a dense intrinsic reward that measures each candidate's contextual semantic closeness to the reference token in the context-conditioned semantic space. The key insight is that the last-layer hidden state at each step encodes the model's understanding of the entire context. A token's output logit is determined solely by the product of this hidden state and the corresponding column of the LLM head, which can be viewed as the projection of that token's vector in the LLM head onto the direction of context in a high-dimensional semantic space. Therefore, the product of the hidden state with the difference between two token vectors in the LLM head directly measures their semantic distance under the current context, which is exactly the logit difference. CCD leverages this contextual semantic signal to assign higher rewards to near-miss candidates and lower rewards to distant ones, transforming token-level optimization from rigid path-following into flexible exploration of valid alternatives. This provides dense rewards in LLM training.

We propose \textbf{Contextual Credit Diffusion (CCD)}. Instead of concentrating the training signal on a single reference token,
CCD diffuses its credit to nearby candidate tokens. The diffusion is guided by the model's own predictive structure under the current context. The key insight is that the last-layer hidden state at each step encodes the model's understanding of the entire context. A token's output logit is determined solely by the product of this hidden state and the corresponding column of the LLM head, which can be viewed as the projection of that token's vector in the LLM head onto the direction of context in a high-dimensional semantic space. Therefore, the product of the hidden state with the difference between two token vectors in the LLM head directly measures their predictive proximity under the current context, which is exactly the logit difference. 
We define a \textbf{CCD coefficient} that quantifies how interchangeable a candidate token is with the reference token under the current context based on this logit gap.
Candidates with smaller gaps are closer to the reference and receive more diffused credit,
while distant candidates receive less. In this way, CCD turns single-reference supervision into context-dependent local credit diffusion. The reference token retains the strongest signal, while part of its credit is smoothly propagated to nearby alternatives.

Importantly, CCD operates at the level of next-token prediction---the fundamental working principle of all LLMs---by assigning dense rewards across the vocabulary at each time step. This makes CCD independent of any specific training paradigm: it can be plugged into SFT, GRPO, PPO, or any method that optimizes token-level decisions. Moreover, CCD introduces \textbf{negligible training overhead}, which we will detail in Section~\ref{sec:experiment}.

To directly validate that CCD's reward captures genuine contextual interchangeability, we sample 100,000 candidate tokens with CCD coefficient above \(0.1\) and replace the reference token at their positions. We then compare the final outcome generated from the reference token and the candidate token. Remarkably, when the CCD coefficient is above \(0.1\), the two final answers agree in over \(80\%\) of cases; when the coefficient exceeds \(0.9\), the agreement rate reaches \(100\%\). These high agreement rates provide direct empirical evidence that CCD's reward effectively identifies alternative tokens that lead to the same outcome, confirming that it rewards different paths that converge to the same answer. We evaluate CCD on six reasoning benchmarks. Under both RL and SFT settings, CCD consistently improves over baselines.

Our contributions can be summarized as follows:
\begin{itemize}
    \item We propose \textbf{Contextual Credit Diffusion (CCD)}, a novel training paradigm that diffuses the credit of a single reference token to other tokens in the vocabulary based on their contextual predictive proximity to the reference. This dense reward mechanism offers a potential solution to both the credit assignment problem in RL and the label-fitting problem in SFT, without requiring any additional teacher model.
    \item Through a replacement experiment on 100,000 candidate tokens, we demonstrate that tokens with high CCD coefficient lead to the same final outcomes as the reference token in most cases, providing evidence that CCD's reward captures alternative valid paths.
    \item We evaluate CCD on six reasoning benchmarks under both RL and SFT pipelines. CCD shows consistent improvements over baselines, verifying its effectiveness in both RL and SFT.
\end{itemize}

\section{Preliminaries}\label{sec:preliminary}

We first formalize the training objectives for RL and SFT methods. We then unify them under a common policy-gradient view, which lays the foundation for our proposed method.

\subsection{Reinforcement Learning via Policy Optimization Methods}

Policy optimization methods such as PPO and GRPO optimize the model toward maximizing expected rewards from verifiable outcomes. These methods share a common structure: they sample actions from the current policy, compute an advantage \(A_t\) for each token position, and optimize the following objective:
\[
\mathcal{L}_{\text{RL}} = -\frac{1}{T} \sum_{t=1}^{T} A_t \cdot \log \pi_\theta(a_t \mid s_t),
\]
where \(\pi_\theta\) is the model's policy distribution over the vocabulary, \(a_t\) is the token sampled by the model at time step \(t\), and \(s_t\) denotes the context history up to time \(t\).

\subsection{Supervised Fine-Tuning}

Supervised fine-tuning (SFT) trains a language model to predict the next token given a context. Given a sequence of tokens of length \(T\), the model maximizes the log-likelihood of each ground-truth token conditioned on previous tokens. The loss for a single sequence is:
\[
\mathcal{L}_{\text{SFT}} = -\frac{1}{T} \sum_{t=1}^{T} \log \pi_\theta(y_t \mid s_t),
\]
where \(y_t\) is the ground-truth label token at position \(t\).

\subsection{A Unified View: Forced-Reference Policy Gradient}

Despite their apparent differences, RL and SFT share a common mathematical structure. Observe that both objectives can be written as:
\[
\mathcal{L}_{\text{RL}} = -\frac{1}{T} \sum_{t=1}^{T} \underbrace{A_t}_{w_t} \cdot \log \pi_\theta(\underbrace{a_t}_{a_t^{\text{ref}}} \mid s_t).
\]
\[
\mathcal{L}_{\text{SFT}} = -\frac{1}{T} \sum_{t=1}^{T} \underbrace{1}_{w_t} \cdot \log \pi_\theta(\underbrace{y_t}_{a_t^{\text{ref}}} \mid s_t),
\]

In both cases, at each token position \(t\), the objective optimizes the log-probability of a single reference token \(a_t^{\text{ref}}\) (the sampled action in RL, the label in SFT), scaled by a weight \(w_t\) (constant 1 in SFT, advantage \(A_t\) in policy optimization). This yields a unified formulation:
\[
\mathcal{L} = -\frac{1}{T} \sum_{t=1}^{T} w_t \cdot \log \pi_\theta(a_t^{\text{ref}} \mid s_t).
\]

This \textbf{single-reference} paradigm forces the model to optimize the log-probability of a single reference token at each position, increasing it under a positive advantage and decreasing it under a negative one. While other tokens obtain gradients through softmax normalization, they receive no explicit optimization signal, even though the model naturally assigns them non-zero probabilities.

\section{Next-Token Decision Framework} \label{sec:framework}

This paper reframes next-token prediction as a one-step decision-making problem. At each time step \(t\), the model observes a state \(s_t\) (the context history) and selects an action from its policy distribution \(\pi_\theta(\cdot \mid s_t)\) over the vocabulary \(\mathcal{V}\). We define a reward function \(r(a, s_t)\) that assigns a scalar reward to each candidate action \(a \in \mathcal{V}\).

The training objective then maximizes the expected reward under the policy:
\[
\mathcal{J}(\theta) = \frac{1}{T} \sum_{t=1}^{T} \sum_{a \in \mathcal{V}} \pi_\theta(a \mid s_t) \cdot r(a, s_t).
\]

The reward is treated as a detached quantity during optimization. Specifically, we do not differentiate through the reward when computing policy updates. The resulting surrogate gradient is:

\[
g(\theta) = \frac{1}{T} \sum_{t=1}^{T} \sum_{a \in \mathcal{V}}
r(a,s_t) \cdot \nabla_\theta \pi_\theta(a \mid s_t).
\]

Applying the log-derivative trick
\(\nabla_\theta \pi = \pi \cdot \nabla_\theta \log \pi\),
we obtain:
\[
g(\theta) = \frac{1}{T} \sum_{t=1}^{T} \sum_{a \in \mathcal{V}}
\pi_\theta(a \mid s_t) \cdot r(a,s_t)
\cdot \nabla_\theta \log \pi_\theta(a \mid s_t).
\]

In this expression, \(\pi_\theta(a \mid s_t)\) serves as a weighting coefficient and should be treated as a constant with respect to the gradient. Therefore, we can define a surrogate loss:
\[
\mathcal{L}(\theta) = -\frac{1}{T} \sum_{t=1}^{T} \sum_{a \in \mathcal{V}} \text{sg}[\pi_\theta(a \mid s_t)] \cdot r(a, s_t) \cdot \log \pi_\theta(a \mid s_t),
\]
where \(\text{sg}[\cdot]\) denotes stop-gradient. Minimizing \(\mathcal{L}(\theta)\) via gradient descent yields the same gradient as maximizing \(\mathcal{J}(\theta)\).

Within this framework, existing methods can be seen as specific choices of the reward function \(r(a, s_t)\).:
\begin{itemize}
    \item \textbf{SFT and RL:} From the next-token decision perspective, these two paradigms can be understood from two equivalent angles:
    \begin{itemize}
        \item \textbf{Reward view:} The reward for the reference token is \(1 / \pi_\theta(a_t \mid s_t)\) in SFT and \(A_t / \pi_\theta(a_t \mid s_t)\) in RL, while all other tokens receive 0.
        \item \textbf{Sampling approximation view:} The expectation over the full vocabulary is approximated by a single sampled token. SFT forces the label token, whose reward is always 1. RL samples an action from the current policy, whose reward is the advantage \(A_t\). 
    \end{itemize}
    
    \item \textbf{DFT}~\citep{wu2025generalization}: \(r(a, s_t) = 1\) if \(a = y_t\), and \(0\) otherwise.
    
    \item \textbf{OTR}~\citep{ming2025one}: \(r(a, s_t) = 1\) if \(a = y_t\), and a negative constant otherwise.

    \item \textbf{OPD}~\citep{agarwal2024policy}: \(r(a, s_t) = \log \frac{\pi_{\text{teacher}}(a \mid s_t)}{\pi_\theta(a \mid s_t)}\), where \(\pi_{\text{teacher}}\) is the teacher model's probability.
\end{itemize}

OPD distinguishes each token based on the KL divergence between the teacher and student distributions, but it requires an additional teacher model. Other methods share the same limitation: they assign identical rewards to all non-reference tokens. What's more, DFT and OTR both operate on SFT, and to our knowledge, no work has improved RL in this regard. Our proposed method, CCD, replaces this uniform reward with a dense, context-aware reward that reflects each candidate's contextual predictive proximity to the reference. CCD can be plugged into both SFT and RL.

\section{Method} \label{sec:method}
\subsection{How to Design Rewards}

The one-token decision framework in Section \ref{sec:framework} reduces the training objective to a choice of the reward function \(r(a, s_t)\). Designing such a reward function is far from trivial, as it requires defining a meaningful scalar for each token at each position that reflects the model's current context and semantic objective. We answer this question through two insights that guide our reward design.
\subsubsection{Insights of Reward Design}
\paragraph{Insight 1: Reward Depends on Context.}

Language models predict the next token based on the preceding context. The same token can carry entirely different meanings in different contexts. The token ``3'' in a math problem means a numeric value; in an address, it means a house number. Therefore, the reward must be context-aware.

\paragraph{Insight 2: Reward Relates to the Reference Token.}

In both RL and SFT, the reference token provides the primary training signal. Therefore, the reward must reflect the relationship between each candidate and the reference token.

% These two insights together point to a natural design: the reward of a candidate token should be determined by its distance to the reference token, measured in a context-conditioned space. 

% We now translate the two insights from the previous section into a concrete reward function. \textbf{The key to our method is to leverage the LLM's own powerful language modeling capability.}
These two insights together point to a natural design: the reward of a candidate token should be determined by its relationship to the reference token under the current context.

\paragraph{Contextual Interchangeability.}
Given the same preceding context $s_t$, we say that two tokens are
\emph{contextually interchangeable} if choosing either token at position $t$
can lead to subsequent continuations that preserve the same underlying
semantics or downstream outcome.
Importantly, contextual interchangeability is not an intrinsic property of
the token pair, but depends on the context in which the tokens are considered.

Our goal is therefore to assign higher rewards to candidate tokens that are
more interchangeable with the reference token under the current context.
Directly measuring such interchangeability, however, would require rolling out
the continuation from each candidate token and evaluating its downstream
effect, which is prohibitively expensive over the vocabulary.
We therefore seek an efficient proxy that can be obtained directly from the
current model.

\textbf{The key to our method is to leverage the LLM's own powerful language
modeling capability.}
We use the model's context-conditioned predictive structure to estimate how
interchangeable a candidate token is with the reference token, and translate
this estimate into a dense reward.

\subsubsection{Contextual Predictive Distance in Language Models}
Here we explain why the difference between the logits of two tokens is sufficient to capture how interchangeable they are under the current context.

Language models encode the context into the last-layer hidden state \(h_t \in \mathbb{R}^d\) at each step \(t\). Its norm \(\|h_t\|\) is stabilized by the preceding layer normalization, so \(h_t\) can be viewed as a context-defined direction in the high-dimensional space. The model also maintains a projection matrix \(W \in \mathbb{R}^{d \times |\mathcal{V}|}\), which is the language model head. Each column \(W_a\) corresponds to a token \(a\) in the vocabulary. The probability over the entire vocabulary is obtained by applying softmax to the logits, where the logit for token \(a\) is
\[
\text{logit}(a) = h_t \cdot W_a.
\]
This can be viewed as the projection of the token's corresponding vector in the projection matrix onto the context direction. The longer this projection, the higher the token's logit and thus its probability. Through pretraining, the model learns the relationship between each token's vector and the various context directions it encounters, so that the same token can exhibit drastically different projection lengths under different contexts.

Thus, if we consider the projection of the difference between two token vectors onto the context direction, we obtain:
\[
|h_t \cdot (W_a - W_b)| = |\text{logit}(a) - \text{logit}(b)|.
\]
This quantity measures the model's contextual predictive discrepancy between the two tokens: how differently the model scores them under the current context. A small discrepancy indicates that the model treats the two tokens as near-interchangeable choices, while a large discrepancy indicates a clear preference. Since \(\|h_t\|\) is bounded, this discrepancy reflects directional alignment rather than vector magnitude.

\subsubsection{Reward as a Contextual Predictive Function}

The contextual predictive discrepancy between a candidate token \(a\) and the reference token \(a_t^{\text{ref}}\) is
\[
d(a, a_t^{\text{ref}}) = |h_t \cdot (W_a - W_{a_t^{\text{ref}}})| = |\text{logit}(a) - \text{logit}(a_t^{\text{ref}})|.
\]

We convert this discrepancy into a proximity coefficient, which we term the \textbf{CCD coefficient}, via exponential decay:
\[
\phi(a, s_t) = \exp\left(-\frac{|h_t \cdot (W_a - W_{a_t^{\text{ref}}})|}{\tau}\right),
\]
where \(\tau\) is a scaling factor that controls the smoothness of the coefficient distribution. This coefficient measures how close token \(a\) is to the reference token under the current context. When \(a = a_t^{\text{ref}}\), the discrepancy is \(0\) and the coefficient is \(1\); as \(a\) moves farther away, the coefficient decays toward \(0\). This coefficient is computed with stop-gradient, as it serves only as a weighting signal rather than a differentiable objective.

We then diffuse the credit of the reference token across the vocabulary by scaling this coefficient with \(w_t\):
\[
r_{\text{CCD}}(a, s_t) = w_t \cdot \exp\left(-\frac{|h_t \cdot (W_a - W_{a_t^{\text{ref}}})|}{\tau}\right)
=
\begin{cases}
A_t \cdot \exp\left(-\dfrac{|h_t \cdot (W_a - W_{a_t^{\text{ref}}})|}{\tau}\right), & \text{for RL}, \\[2ex]
1 \cdot \exp\left(-\dfrac{|h_t \cdot (W_a - W_{a_t^{\text{ref}}})|}{\tau}\right), & \text{for SFT},
\end{cases}
\]
where \(A_t\) is the advantage in RL. Instead of concentrating all credit on a single reference token, this reward spreads it over tokens that the model considers near-interchangeable with the reference, with the magnitude of each token's share determined by its contextual predictive proximity.

\subsection{Contextual Credit Diffusion}

As discussed in Section \ref{sec:framework}, the training objective of CCD is to maximize the expected reward under the current policy:
\[
\mathcal{J} = \frac{1}{T} \sum_{t=1}^{T} \sum_{a \in \mathcal{V}} \pi_\theta(a \mid x_{<t}) \cdot r_{\text{CCD}}(a, x_{<t}).
\]
In practice, we restrict the summation to the top-\(k\) tokens at each position:
\[
\mathcal{J}^{\text{top-}k} = \frac{1}{T} \sum_{t=1}^{T} \sum_{a \in \mathcal{T}_t} \pi_\theta(a \mid x_{<t}) \cdot r_{\text{CCD}}(a, x_{<t}),
\]
where \(\mathcal{T}_t = \operatorname{TopK}(\pi_\theta(\cdot \mid x_{<t}))\). This is justified for two reasons: first, the manifold of natural language is low-dimensional, so at any given position only a small subset of the vocabulary forms a meaningful continuation; second, it significantly reduces memory usage during training. Note that we always include \(a_t^{\mathrm{ref}}\) in \(\mathcal{T}_t\), even if it is not among the top-\(k\) tokens, so that the primary supervision signal is never removed. Ablation studies on top-\(k\) are provided in Appendix~\ref{app:ablation_study}.

For RL, the objective and the corresponding surrogate loss are
\[
\mathcal{J}_{\text{RL}} = \frac{1}{T} \sum_{t=1}^{T} A_t \sum_{a \in \mathcal{T}_t} \pi_\theta(a \mid x_{<t}) \cdot \exp\left(-\frac{|h_t \cdot (W_a - W_{a_t})|}{\tau}\right),
\]
\[
\mathcal{L}_{\text{RL}} = -\frac{1}{T} \sum_{t=1}^{T} A_t \sum_{a \in \mathcal{T}_t} \text{sg}[\pi_\theta(a \mid x_{<t})] \cdot \text{sg}\left[\exp\left(-\frac{|h_t \cdot (W_a - W_{a_t})|}{\tau}\right)\right] \cdot \log \pi_\theta(a \mid x_{<t}).
\]

For SFT, the objective and the corresponding surrogate loss are
\[
\mathcal{J}_{\text{SFT}} = \frac{1}{T} \sum_{t=1}^{T} \sum_{a \in \mathcal{T}_t} \pi_\theta(a \mid x_{<t}) \cdot \exp\left(-\frac{|h_t \cdot (W_a - W_{y_t})|}{\tau}\right),
\]
\[
\mathcal{L}_{\text{SFT}} = -\frac{1}{T} \sum_{t=1}^{T} \sum_{a \in \mathcal{T}_t} \text{sg}[\pi_\theta(a \mid x_{<t})] \cdot \text{sg}\left[\exp\left(-\frac{|h_t \cdot (W_a - W_{y_t})|}{\tau}\right)\right] \cdot \log \pi_\theta(a \mid x_{<t}).
\]

where \(\text{sg}[\cdot]\) denotes stop-gradient. We use \(k=10\) in all experiments.

\section{Experiments}\label{sec:experiment}

\subsection{Experiment Setup}
\paragraph{Models.}
For RL experiments, we use Qwen3-1.7B-Base, Qwen3-4B-Base and Qwen3-8B-Base. For SFT experiments, we use Qwen3-4B-Base and Qwen3-8B-Base.

\paragraph{Training Datasets.}
For RL experiments, we use DAPO-MATH-17K~\citep{dapo}, a dataset of mathematical problems with verifiable answers. For SFT experiments, we use the Int~\citep{yang2026int} dataset, which contains over 4,500 high-quality mathematical competition problems with step-by-step solutions.

\paragraph{Baselines.}
For RL experiments, we compare against standard GRPO and DAPO~\citep{dapo}. Since CCD is a plug-in reward mechanism that operates at the token level, we evaluate it as GRPO+CCD and DAPO+CCD to demonstrate its compatibility with existing policy optimization methods. For SFT experiments, we compare against SFT, DFT~\citep{wu2025generalization}, EAFT~\citep{diao2026entropy}, and Label Smoothing~\citep{szegedy2016rethinking}. 

\paragraph{Evaluation Benchmarks.}
We evaluate on six mathematical reasoning benchmarks: AIME24 and AIME25, AMC, MATH500, Minerva, and OlympiadBench.

\paragraph{Training Details.}
For RL experiments, we use the verl~\citep{verl} framework.
For GRPO, we train for 3 epochs with a training batch size of 64 (660 steps), sampling 8 responses per prompt and computing group-normalized advantages.
For DAPO, we train for 10 epochs with a generation batch size of 256 and a training batch size of 64 (550 steps).
For SFT experiments, we train all models for 3 epochs.

For CCD, we conservatively set $\tau=1.0$ for SFT, as it operates exclusively in the positive-advantage regime and its ground-truth reference tokens may differ substantially from the model's current predictive distribution. For RL, we set $\tau=5.0$, while noting that the appropriate temperature depends on the model's capability. We use $k=10$ for top-$k$ truncation in both settings. Detailed ablation studies and an analysis of the entropy dynamics are provided in Appendix~\ref{app:ablation_study}.

% Ablation studies on these hyperparameters are provided in Appendix~\ref{app:ablation_study}.

\subsection{Main Results}
\begin{table}[t]
\centering
\caption{Performance on mathematical reasoning benchmarks
(avg@16, \%). }
\label{tab:rl-results}
\begin{tabular}{@{}l*{7}{c}@{}}
\toprule
\textbf{Method} & \textbf{AIME24} & \textbf{AIME25} & \textbf{AMC}
& \textbf{MATH500} & \textbf{Minerva} & \textbf{Olympiad} & \textbf{Avg} \\
\midrule
\multicolumn{8}{@{}l}{\textbf{Qwen3-1.7B-Base}} \\
\addlinespace[2pt]
Initial Model & 4.1 & 1.7 & 23.2 & 48.9 & 8.9 & 17.1 & 17.3 \\
\addlinespace[3pt]
GRPO & 5.0 & 2.6 & 25.7 & 58.4 & 11.3 & 20.8 & 20.6 \\
\rowcolor{CCDblue}
\textbf{GRPO+CCD} & \textbf{14.0} & \textbf{4.2} & \textbf{28.9} & \textbf{64.7} & \textbf{14.6} & \textbf{23.5} & \textbf{25.0} \\
\addlinespace[3pt]
DAPO & 6.7 & 2.3 & \textbf{28.1} & 57.5 & 10.6 & 19.8 & 20.8 \\
\rowcolor{CCDblue}
\textbf{DAPO+CCD} & \textbf{12.1} & \textbf{4.8} & 27.3 & \textbf{68.3} & \textbf{13.1} & \textbf{21.9} & \textbf{24.6} \\
\midrule
\multicolumn{8}{@{}l}{\textbf{Qwen3-4B-Base}} \\
\addlinespace[2pt]
Initial Model & 9.3 & 6.1 & 36.6 & 60.6 & 14.8 & 27.1 & 25.8 \\
\addlinespace[3pt]
GRPO & 10.6 & 13.1 & 40.3 & 74.2 & 17.2 & 30.0 & 30.9 \\
\rowcolor{CCDblue}
\textbf{GRPO+CCD} & \textbf{11.4} & \textbf{15.2} & \textbf{45.3} & \textbf{75.2} & \textbf{21.1} & \textbf{34.4} & \textbf{33.8} \\
\addlinespace[3pt]
DAPO & \textbf{9.6} & 8.4 & 41.7 & 74.4 & 16.8 & 31.5 & 30.4 \\
\rowcolor{CCDblue}
\textbf{DAPO+CCD} & 7.3 & \textbf{12.7} & \textbf{46.5} & \textbf{75.4} & \textbf{20.0} & \textbf{34.8} & \textbf{32.8} \\
\midrule
\multicolumn{8}{@{}l}{\textbf{Qwen3-8B-Base}} \\
\addlinespace[2pt]
Initial Model & 10.8 & 8.5 & 37.6 & 61.1 & 15.6 & 27.7 & 26.9 \\
\addlinespace[3pt]
GRPO & 12.5 & 14.1 & 48.0 & 74.5 & 20.4 & 34.5 & 34.0 \\
\rowcolor{CCDblue}
\textbf{GRPO+CCD} & \textbf{18.5} & \textbf{17.1} & \textbf{48.5} & \textbf{76.4} & \textbf{22.0} & \textbf{36.1} & \textbf{36.4} \\
\addlinespace[3pt]
DAPO & 8.3 & 12.5 & 50.6 & 76.7 & 16.8 & \textbf{38.0} & 33.8 \\
\rowcolor{CCDblue}
\textbf{DAPO+CCD} & \textbf{13.8} & \textbf{22.3} & \textbf{52.3} & \textbf{78.7} & \textbf{26.2} & 37.9 & \textbf{38.5} \\
\bottomrule
\end{tabular}
\end{table}

% \begin{table}[t]
% \centering
% \caption{SFT results on mathematical reasoning benchmarks (avg@16, \%). All numbers are reported as accuracy.}
% \label{tab:sft-results}
% \renewcommand{\arraystretch}{1.1}
% \resizebox{\textwidth}{!}{%
% \begin{tabular}{l|c|ccccccc}
% \hline
% \textbf{Model} & \textbf{Method} & \textbf{AIME24} & \textbf{AIME25} & \textbf{AMC} & \textbf{MATH500} & \textbf{Minerva} & \textbf{Olympiad} & \textbf{Avg} \\
% \hline
% \multirow{6}{*}{Qwen3-4B-Base} 
% & Initial Model & 9.3 & 6.1 & 36.6 & 60.6 & 14.8 & 27.1 & 25.8 \\
% & SFT & 15.0 & 12.7 & 43.7 & 71.9 & 22.7 & \textbf{36.5} & 33.8 \\
% & DFT & \textbf{15.6} & 13.1 & 44.5 & 76.7 & 29.4 & 34.1 & 35.6 \\
% & EAFT & 12.7 & 16.0 & 45.6 & 70.0 & 22.6 & 33.5 & 33.4 \\
% & Label Smoothing & 5.8 & 8.5 & 33.4 & 53.5 & 16.2 & 24.7 & 23.7 \\
% &\textbf{ CCD (ours) }& 14.0 & \textbf{16.8} & \textbf{46.7} & \textbf{76.9} & \textbf{30.3} & 35.6 & \textbf{36.7} \\
% \hline
% \multirow{6}{*}{Qwen3-8B-Base}
% & Initial Model & 10.8 & 8.5 & 37.6 & 61.1 & 15.6 & 27.7 & 26.9 \\
% & SFT & 17.5 & \textbf{17.1} & 50.1 & 70.6 & 24.6 & 37.1 & 36.2 \\
% & DFT & 15.2 & 14.0 & 50.8 & 80.1 & 27.8 & 39.5 & 37.9 \\
% & EAFT & \textbf{20.4} & 16.2 & 50.2 & 66.2 & 21.8 & 35.6 & 35.1 \\
% & Label Smoothing & 13.1 & 12.9 & 41.2 & 58.5 & 17.4 & 30.4 & 28.9 \\
% & \textbf{CCD (ours)} & 18.1 & \textbf{17.1} & \textbf{51.6} & \textbf{80.6} & \textbf{28.8} & \textbf{40.0} & \textbf{39.4} \\
% \hline
% \end{tabular}
% }
% \end{table}
\begin{table}[t]
\centering
\caption{SFT results on mathematical reasoning benchmarks (avg@16, \%).}
\label{tab:sft-results}
\small
\setlength{\tabcolsep}{2.5pt}
\renewcommand{\arraystretch}{1.15}

\begin{tabular}{@{}ll*{7}{c}@{}}
\toprule
\textbf{Model} & \textbf{Method}
& \textbf{AIME24} & \textbf{AIME25} & \textbf{AMC}
& \textbf{MATH500} & \textbf{Minerva} & \textbf{Olympiad} & \textbf{Avg} \\
\midrule

\multirow{6}{*}{\textbf{Qwen3-4B-Base}}
& Initial Model & 9.3 & 6.1 & 36.6 & 60.6 & 14.8 & 27.1 & 25.8 \\
& SFT & 15.0 & 12.7 & 43.7 & 71.9 & 22.7 & \textbf{36.5} & 33.8 \\
& DFT & \textbf{15.6} & 13.1 & 44.5 & 76.7 & 29.4 & 34.1 & 35.6 \\
& EAFT & 12.7 & 16.0 & 45.6 & 70.0 & 22.6 & 33.5 & 33.4 \\
& Label Smoothing & 5.8 & 8.5 & 33.4 & 53.5 & 16.2 & 24.7 & 23.7 \\
\rowcolor{CCDblue}
& \textbf{CCD (ours)} & 14.0 & \textbf{16.8} & \textbf{46.7}
& \textbf{76.9} & \textbf{30.3} & 35.6 & \textbf{36.7} \\

\midrule

\multirow{6}{*}{\textbf{Qwen3-8B-Base}}
& Initial Model & 10.8 & 8.5 & 37.6 & 61.1 & 15.6 & 27.7 & 26.9 \\
& SFT & 17.5 & \textbf{17.1} & 50.1 & 70.6 & 24.6 & 37.1 & 36.2 \\
& DFT & 15.2 & 14.0 & 50.8 & 80.1 & 27.8 & 39.5 & 37.9 \\
& EAFT & \textbf{20.4} & 16.2 & 50.2 & 66.2 & 21.8 & 35.6 & 35.1 \\
& Label Smoothing & 13.1 & 12.9 & 41.2 & 58.5 & 17.4 & 30.4 & 28.9 \\
\rowcolor{CCDblue}
& \textbf{CCD (ours)} & 18.1 & \textbf{17.1} & \textbf{51.6}
& \textbf{80.6} & \textbf{28.8} & \textbf{40.0} & \textbf{39.4} \\

\bottomrule
\end{tabular}
\end{table}

Tables~\ref{tab:rl-results} and~\ref{tab:sft-results} show that CCD consistently improves both RL and SFT across all model scales. In RL, CCD raises GRPO and DAPO by 2.4--4.7 points on average. In SFT, CCD outperforms standard SFT by 2.9--3.2 points. These results demonstrate that CCD is a general and effective token-level training objective for reasoning tasks, regardless of whether the reference token comes from a label or a sampled action. Training dynamics are provided in Appendix~\ref{app:ablation_study}.

\subsection{Replacement experiment: Validation of Contextual Interchangeability}
% \begin{figure}[t]
% \centering
% \includegraphics[width=\textwidth]{figs/sft_example.pdf}
% \caption{Reward distribution at a single token position in an SFT example. The reference token is the ground-truth token from the dataset, marked with `>>' and `<<' (highlighted in yellow)}
% \label{fig:sft_example_visualization}
% \end{figure}
% \begin{figure}[t]
% \centering
% \includegraphics[width=\textwidth]{figs/rl_example.pdf}
% \caption{Reward distribution at a single token position in an RL example. The reference token is the action sampled from the model's rollout, marked with `>>` and `<<` (highlighted in yellow).}
% \label{fig:rl_example_visualization}
% \end{figure}

\begin{figure}[t]
\centering
\includegraphics[width=1.0\textwidth]{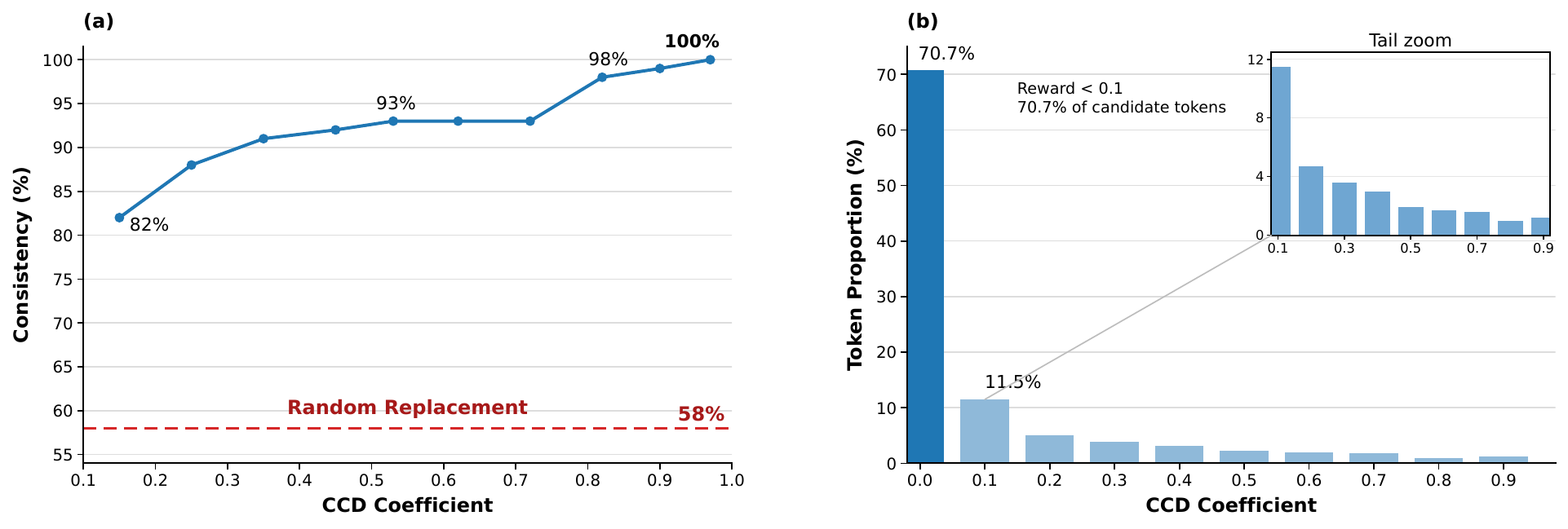}
\caption{Left: Agreement rate of final answers between generation conditioned on reference token versus candidate token, grouped by CCD coefficient range. Right: The distribution of CCD coefficients among the top-10 tokens. Most tokens have a CCD coefficient below 0.1. This indicates that only a very small fraction of tokens at any position can lead to a valid answer.}
\label{fig:reward-agreement}
\end{figure}

To directly validate that CCD's proximity coefficient captures genuine contextual interchangeability, we design a substitution experiment. The core question is: \emph{if we replace a reference token with another token that receives a high CCD coefficient, does the model still arrive at the same final answer?}

% \paragraph{Experimental Design.}
% We sample 100,000 candidate tokens from the training data whose proximity coefficient exceeds \(0.1\) and which are not the reference token. For each candidate token \(a^{\text{cand}}\), we identify its position \(t\) and the corresponding reference token \(a^{\text{ref}}\), and compute the CCD proximity coefficient relative to \(a^{\text{ref}}\) under the current context as defined in Section~\ref{sec:method}:
% \[
% \phi(a^{\text{cand}}, x_{<t}) = \exp\left(-\frac{|\text{logit}(a^{\text{cand}}) - \text{logit}(a^{\text{ref}})|}{\tau}\right).
% \]

% For each sampled candidate, we perform greedy decoding at its corresponding position under two conditions: (1) using the reference token \(a^{\text{ref}}\), and (2) using the candidate token \(a^{\text{cand}}\) at that position. We then compare whether the final answers generated under these two conditions are identical.

\paragraph{Experimental Design.}
We construct a mixed evaluation set consisting of 3,000 problems from the RL training dataset and 3,000 problems from the SFT training dataset. For the RL portion, the reference responses are generated by on-policy rollouts, whereas for the SFT portion, we use the ground-truth responses. All experiments are conducted using Qwen3-4B-Base with $\tau=5$.

We first randomly sample 10,000 token positions from these responses and identify non-reference candidate tokens whose CCD proximity coefficients exceed 0.1. If these positions yield fewer than 100,000 eligible candidates, we continue sampling additional positions until the pool contains at least 100,000 eligible candidates. We then randomly select 100,000 candidates from this pool for the replacement experiment. For each candidate token \(a^{\text{cand}}\), we identify its position \(t\) and the corresponding reference token \(a^{\text{ref}}\), and compute the CCD proximity coefficient relative to \(a^{\text{ref}}\) under the current context as defined in Section~\ref{sec:method}:
\[
\phi(a^{\text{cand}}, x_{<t}) = \exp\left(-\frac{|\text{logit}(a^{\text{cand}}) - \text{logit}(a^{\text{ref}})|}{\tau}\right).
\]

For each selected candidate, we retain the original prefix preceding its position and perform two independent greedy continuations using the same model: one conditioned on the original reference token and the other conditioned on the candidate token. We extract the final answers from both continuations and measure their exact agreement. Importantly, agreement is determined by the extracted answers rather than by correctness alone: two correct answers agree, whereas two incorrect answers count as agreeing only if they produce the same incorrect answer. A correct and an incorrect answer are always counted as disagreeing. We additionally conduct a random-replacement control. At the token positions corresponding to these 100,000 candidates, we randomly sample 10 replacement tokens from the vocabulary at each position and evaluate their final-answer agreement using the same procedure.

\paragraph{Results.}
The results are striking. For candidate tokens with proximity coefficient above \(0.1\), the two continuations lead to the same final answer in over \(80\%\) of cases. For those above \(0.9\), the agreement rate reaches \(100\%\). The random replacements achieve only 58\% agreement, providing a baseline for interpreting the substantially higher agreement rates observed for candidates selected by CCD proximity.

Figure~\ref{fig:reward-agreement} visualizes the relationship between the CCD coefficient and final answer agreement. The high consistency provides direct empirical evidence that CCD's reward is not a heuristic but a faithful proxy for contextual interchangeability. \textbf{For a more intuitive illustration, we provide concrete examples in Appendix~\ref{app:case_study}.}

\subsection{Computational Overhead}\label{sec:overhead}

CCD introduces additional computation only at the vocabulary level. The number of tokens \(|\mathcal{V}|\) is negligible compared to the model's parameter count, which is on the order of billions. Moreover, we restrict the reward computation to the top-\(k\) tokens, so the extra FLOPs per step scale as \(k \cdot d\) rather than \(|\mathcal{V}| \cdot d\), which is a tiny fraction of the forward and backward passes through a billion-parameter model. In terms of memory, the top-\(k\) restriction means we only store \(k\) extra scalars per token position, rather than a full vocabulary-sized tensor. For a sequence length of 8192 and \(k=10\), the extra storage per sequence is approximately \(8192 \times 10 \times 2 \approx 160\) KB in bf16 precision, which is negligible compared to the multi-GB memory footprint of a billion-parameter model. Table~\ref{tab:overhead} reports the time per training step. 

\begin{table}[t]
\centering
\caption{Time per training step (s). CCD adds only a small overhead across all settings.}
\label{tab:overhead}
\resizebox{0.7\textwidth}{!}{
\begin{tabular}{l|c|c|c}
\hline
\textbf{Setting} & \textbf{Baseline} & \textbf{+CCD} & \textbf{Overhead} \\
\hline
Qwen3-1.7-Base, GRPO & 146.81 & 149.18 & +1.6\% \\
Qwen3-4B-Base, GRPO & 271.24 & 278.05 & +2.5\% \\
Qwen3-8B-Base, GRPO & 107.87 & 112.04 & +3.9\% \\
Qwen3-4B-Base, SFT & 41.67 & 42.86 & +2.9\% \\
Qwen3-8B-Base, SFT & 68.12 & 68.77 & +1.0\% \\
\hline
\end{tabular}
}
\end{table}

\section{Conclusion}\label{sec:conclusion}

We introduced \textbf{Contextual Credit Diffusion (CCD)}, a general training paradigm that diffuses the credit of a single reference token to other tokens in the vocabulary based on their contextual predictive proximity to the reference. This offers a potential solution to the one-hot supervision problem in SFT and the sparse credit problem in RL without requiring an additional teacher model. A substitution experiment shows that tokens with high CCD coefficients lead to the same final answers as the reference in most cases, confirming that CCD captures genuine contextual interchangeability and rewards multiple valid reasoning paths. Across six mathematical reasoning benchmarks, CCD consistently outperforms strong baselines in both SFT and RL with negligible overhead. Since CCD operates at the level of next-token prediction, it can be plugged into SFT, GRPO, PPO, or any method that optimizes token-level decisions, opening a new direction beyond the single-reference paradigm toward contextual predictive exploration.

\newpage

\subsection*{AI use statement}

In this work, we used generative AI tools for the following required-disclosure 
tasks: implement methods, clean and reformat dataset, interpret results, support qualitative and thematic data analysis, generate synthetic data sets and assist with 
translation. 

We have not used generative AI tools for the following other required-disclosure 
tasks that were relevant to our research but performed entirely by the authors: 
help develop theoretical models or conceptual frameworks, propose or refine 
hypotheses, design or provide feedback on research methodology or experiments.

The remaining required-disclosure tasks are not applicable to this work because 
our study did not involve them: assist in the writing of 
proofs, provide critical ingredients for proving mathematical claims and 
formulate mathematical claims. 

Additionally, we used generative AI tools for the following recommended-disclosure 
tasks: draft parts of a research paper, edit a research paper to improve 
readability, format references, and create or edit software code (for utility 
scripts and visualisation functions). 

We have reviewed all AI-assisted work. Specifically:
\begin{itemize}
  \item All AI-generated code was tested on multiple runs, verified for correctness 
        against expected outputs, and peer-reviewed by at least two authors.
  \item The cleaned dataset was manually inspected for consistency and missing-value 
        handling after AI-assisted preprocessing.
  \item AI-drafted text was substantially revised to match our scientific voice and 
        checked for factual accuracy against our experimental results.
\end{itemize} 

We take responsibility for the final content of this work, including text, 
claims, or artifacts produced with the aid of generative AI. The core research 
ideas, experimental design, and final interpretation of results were performed 
solely by the authors without AI involvement.

\subsection*{Ethics statement}

This paper studies post-training algorithms for LLMs. It does not involve human subjects, personal data, or privacy-sensitive information. All datasets used are publicly available and contain mathematical problems. We foresee no ethical concerns and declare no conflicts of interest.

\subsection*{Reproducibility statement}

We describe our method in detail in Section~\ref{sec:method}. Full implementation details, including hyperparameters and training configurations are provided in Appendix~\ref{app:implementation_detail}.

\bibliography{iclr2027_conference}
\bibliographystyle{iclr2027_conference}

\appendix
\section{Related Work}

\paragraph{Reinforcement Learning for LLMs}Reinforcement learning has become central to LLM post-training, with PPO and GRPO as dominant methods for reasoning tasks where verifiable outcomes provide natural rewards. Recent improvements focus on length normalization~\citep{LASER,sui2025stop,xiang2025just,hammoud2025train,hou2025thinkprune,huang2026hapo,lin2026thickening}, entropy control~\citep{petrenko2026entropy,EntroPIC,jiang2025rethinking,Su2025CEGPPOCE}, and token selection~\citep{Wang2025BeyondT8,Lv2026WhichTM,Hu2026EntropyGatedSP} to improve performance. Almost all existing RL methods share a common blind spot: they apply the reward signal exclusively to the sampled token, ignoring the rich semantic structure encoded in the rest of the vocabulary. CCD addresses this by assigning rewards to every token based on its contextual interchangeability to the sampled action, making it a plug-in enhancement compatible with any policy optimization method without requiring additional models.

\paragraph{Supervised Fine-Tuning}Supervised fine-tuning maximizes the log-likelihood of ground-truth tokens, but recent works find this objective encourages memorization rather than reasoning~\citep{Chu2025SFTMR,Liu2026WhenRF,Kong2026FromRT}. Existing methods try to improve SFT through token selection~\citep{Pang2025TokenCF,Yang2026ExplainableTN,Liu2026ProFitLH}, entropy regularization~\citep{li2024entropic,Chen2026SEDSFTSE,Li2024PreservingDI,diao2026entropy}, label smoothing~\citep{Meister2020GeneralizedER,Huang2025CalibratedLM}, and RL-inspired approaches such as DFT~\citep{wu2025generalization} and OTR~\citep{ming2025one}, which reformulate SFT as a token-level decision problem. Yet all these methods treat every non-reference token identically. This uniform treatment discards the continuous semantic structure of the vocabulary. CCD instead assigns a dense reward that reflects each token's contextual interchangeability to the reference, preserving the nuanced relationships that reasoning tasks depend on.

\section{Ablation Study \(\tau\) and Top-\(k\) and Training Dynamics} \label{app:ablation_study}
\subsection{Ablation Study of \(\tau\)}

\begin{table}[h]
\centering
\caption{Ablation study of \(\tau\) on Qwen3-1.7B-Base and Qwen3-4B-Base with top-\(k=10\) (avg@16, \%).}
\label{tab:tau-ablation}
\renewcommand{\arraystretch}{1.3}
\resizebox{\textwidth}{!}{%
\begin{tabular}{l|l|ccccccc}
\hline
\textbf{Model} & \textbf{Method} & \textbf{AIME24} & \textbf{AIME25} & \textbf{AMC} & \textbf{MATH500} & \textbf{Minerva} & \textbf{OlympiadBench} & \textbf{Avg} \\
\hline
\multirow{4}{*}{Qwen3-1.7B-Base} 
& GRPO & 5.0 & 2.6 & 25.7 & 58.4 & 11.3 & 20.8 & 20.6\\
& GRPO+CCD (\(\tau=1\))  &10.3 &3.3 &26.7 &64.2 &14.3 &22.5 &23.6\\
& GRPO+CCD (\(\tau=5\)) & 14.0 & 4.2 & 28.9 & 64.7 & 14.6 & 23.5 & 25.0 \\
& GRPO+CCD (\(\tau=10\)) & 10.0& 3.3& 24.4&63.2 &13.6 &23.4 & 23.0\\
\hline
\multirow{4}{*}{Qwen3-4B-Base}
& GRPO & 10.6 & 13.1 & 40.3 & 74.2 & 17.2 & 30.0 & 30.9\\
& GRPO+CCD (\(\tau=1\)) &11.9 & 14.0&44.9 & 75.1& 20.6&34.5 &33.5 \\
& GRPO+CCD (\(\tau=5\)) & 11.4 & 15.2 & 45.3 & 75.2 & 21.1 & 34.4 & 33.8\\
& GRPO+CCD (\(\tau=10\)) &11.0 &11.0 &46.8 &75.4 &20.0 &35.1 & 33.2\\
\hline
\end{tabular}
}
\end{table}

\begin{figure}[h]
\centering
\includegraphics[width=\textwidth]{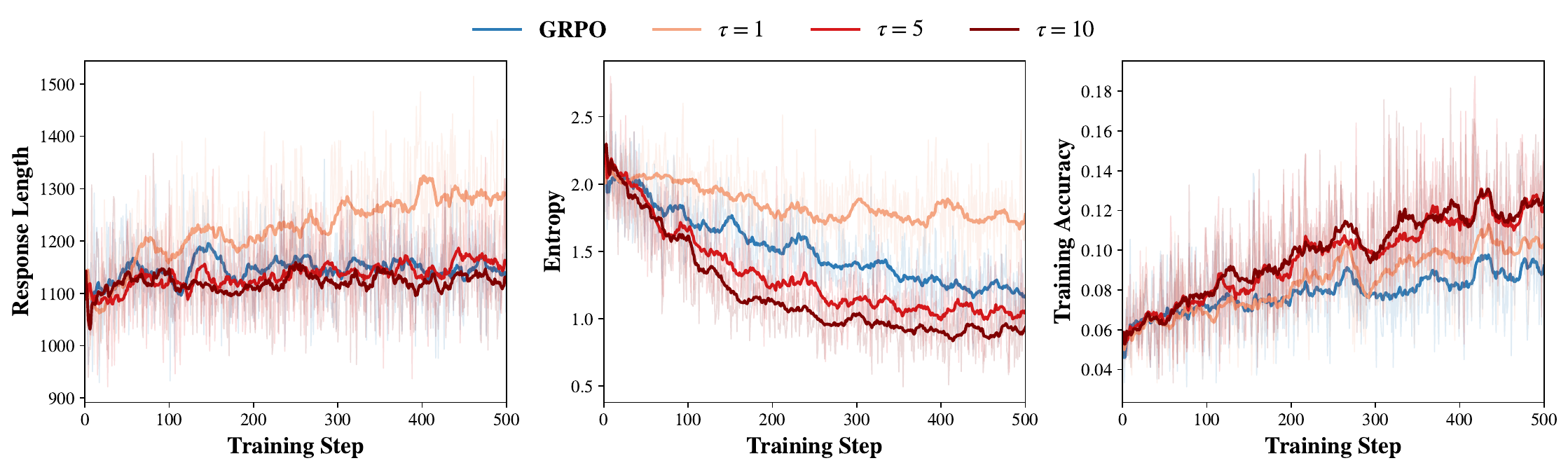}
\caption{Ablation study of \(\tau\) on Qwen3-1.7B-Base with top-\(k=10\). From left to right: response length, entropy, and training accuracy.}
\label{fig:tau-1.7b}
\end{figure}

\begin{figure}[h]
\centering
\includegraphics[width=\textwidth]{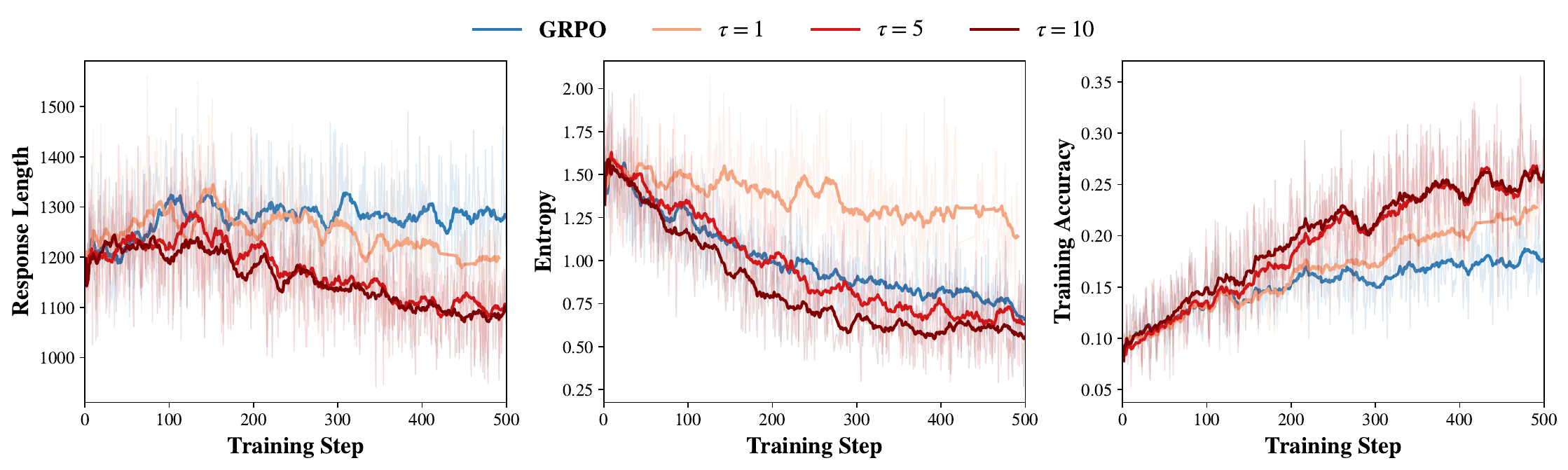}
\caption{Ablation study of \(\tau\) on Qwen3-4B-Base with top-\(k=10\). From left to right: response length, entropy, and training accuracy.}
\label{fig:tau-4b}
\end{figure}

We conduct the \(\tau\) ablation on Qwen3-1.7B-Base and Qwen3-4B-Base with top-\(k = 10\) fixed. Table~\ref{tab:tau-ablation} and Figures~\ref{fig:tau-1.7b} and~\ref{fig:tau-4b} report the results. CCD consistently outperforms GRPO across all values of \(\tau\). On Qwen3-1.7B-Base, CCD achieves its best average accuracy of 25.0 at \(\tau=5\), compared to 20.6 for GRPO; on Qwen3-4B-Base, the best average accuracy is 33.8 at \(\tau=5\), compared to 30.9 for GRPO.

We attribute the effect of \(\tau\) primarily to its impact on entropy. The effect depends on the sign of the advantage. For positive trajectories, a smaller \(\tau\) makes the proximity coefficients of non-reference tokens smaller, so the positive advantage is concentrated more heavily on the reference token. This sharpens the distribution and lowers entropy. For negative trajectories, the opposite holds: a smaller \(\tau\) leaves non-reference tokens only weakly suppressed, while the reference token receives the full negative advantage. Through softmax normalization, the relative probabilities of the non-reference tokens can then rise, keeping entropy high. Since neither Qwen3-1.7B-Base nor Qwen3-4B-Base achieves high training accuracy, their training is dominated by negative trajectories, which explains why entropy increases as \(\tau\) decreases in our experiments.

We further derive a practical recipe for tuning \(\tau\): for a strong model whose entropy grows uncontrollably, \(\tau\) should be lowered to concentrate the reward on the reference token; for a weak model whose entropy grows uncontrollably, \(\tau\) should be raised to avoid the negative-trajectory effect that inflates entropy.

\begin{figure}[t]
    \centering
    \includegraphics[width=\linewidth]{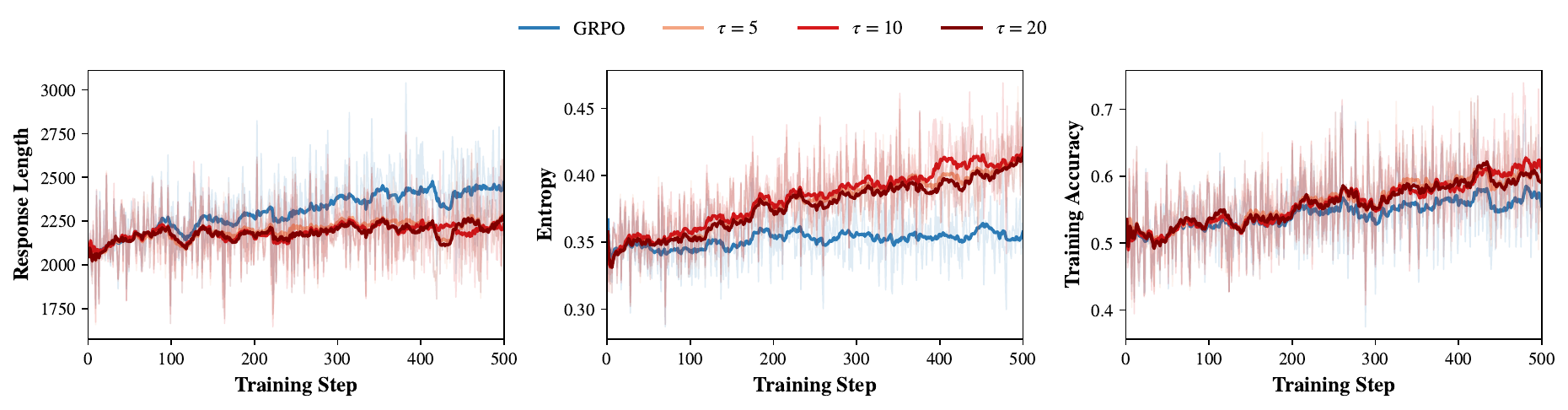}
  
    \caption{Training dynamics of CCD with different proximity temperatures ($\tau=5,10,20$) in the stronger Qwen3-4B training setting. From left to right: response length, entropy, and training accuracy. Larger temperatures generally lead to higher entropy, while all CCD variants achieve higher training accuracy than GRPO.}
   
    \label{tau-strong-4b}
\end{figure}

\paragraph{Behavior in a Stronger-Model Regime.}
To further investigate how the effect of $\tau$ depends on model capability, we examine an additional stronger-model training setting using Qwen3-4B, with $\tau\in\{5,10,20\}$. Figure~\ref{tau-strong-4b} presents the corresponding training dynamics.

In contrast to the weaker-model regime discussed above, \textbf{we observe that larger values of $\tau$ lead to higher training entropy}. This is consistent with the positive-advantage regime becoming more influential as the model achieves higher training accuracy. A larger $\tau$ distributes credit more broadly across non-reference candidates, which can help maintain higher entropy. Importantly, \textbf{all three CCD variants achieve higher training accuracy than standard GRPO}, indicating that CCD remains effective in this regime.

These observations further support our conclusion that \textbf{the effect of $\tau$ on entropy depends on model capability and the balance between positive and negative trajectories}.

\subsection{Ablation Study of Top-\(k\)}

\begin{table}[t]
\centering
\caption{Ablation study of top-\(k\) with \(\tau=5.0\) (avg@16, \%).}
\label{tab:topk-ablation}
\renewcommand{\arraystretch}{1.3}
\resizebox{\textwidth}{!}{%
\begin{tabular}{l|l|ccccccc}
\hline
\textbf{Model} & \textbf{Method} & \textbf{AIME24} & \textbf{AIME25} & \textbf{AMC} & \textbf{MATH500} & \textbf{Minerva} & \textbf{OlympiadBench} & \textbf{Avg} \\
\hline
\multirow{4}{*}{Qwen3-1.7B-Base} 
& GRPO & 5.0 & 2.6 & 25.7 & 58.4 & 11.3 & 20.8 & 20.6\\
& CCD (\(k=10\)) & 14.0 & 4.2 & 28.9 & 64.7 & 14.6 & 23.5 & 25.0  \\
& CCD (\(k=20\)) & 15.2 & 5.2 & 30.7& 63.2 &14.6 &22.9 &25.3 \\
& CCD (\(k=100\)) &11.3 & 4.8 & 29.7 & 63.0 &11.6 & 22.4 & 23.8\\
\hline
\multirow{4}{*}{Qwen3-4B-Base}
& GRPO & 10.6 & 13.1 & 40.3 & 74.2 & 17.2 & 30.0 & 30.9\\\
& CCD (\(k=10\)) & 11.4 & 15.2 & 45.3 & 75.2 & 21.1 & 34.4 & 33.8\ \\
& CCD (\(k=20\)) & 10.2& 12.7& 49.0& 76.1& 20.0&35.2 & 33.9 \\
& CCD (\(k=100\)) &10.0& 16.3&44.9 & 74.4&20.1 &34.0 &  33.3\\
\hline
\end{tabular}
}
\end{table}

\begin{figure}[h]
\centering
\includegraphics[width=\textwidth]{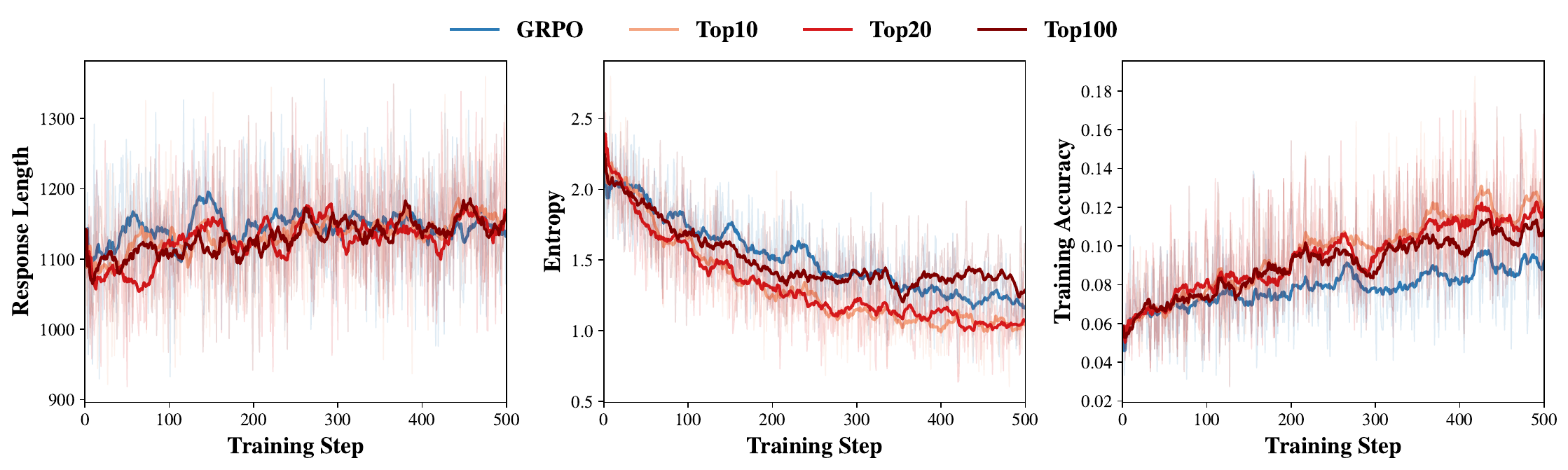}
\caption{Ablation study of top-\(k\) on Qwen3-1.7B-Base with \(\tau=5.0\). From left to right: response length, entropy, and training accuracy}
\label{fig:topk-1.7b}
\end{figure}
\begin{figure}[h]
\centering
\includegraphics[width=\textwidth]{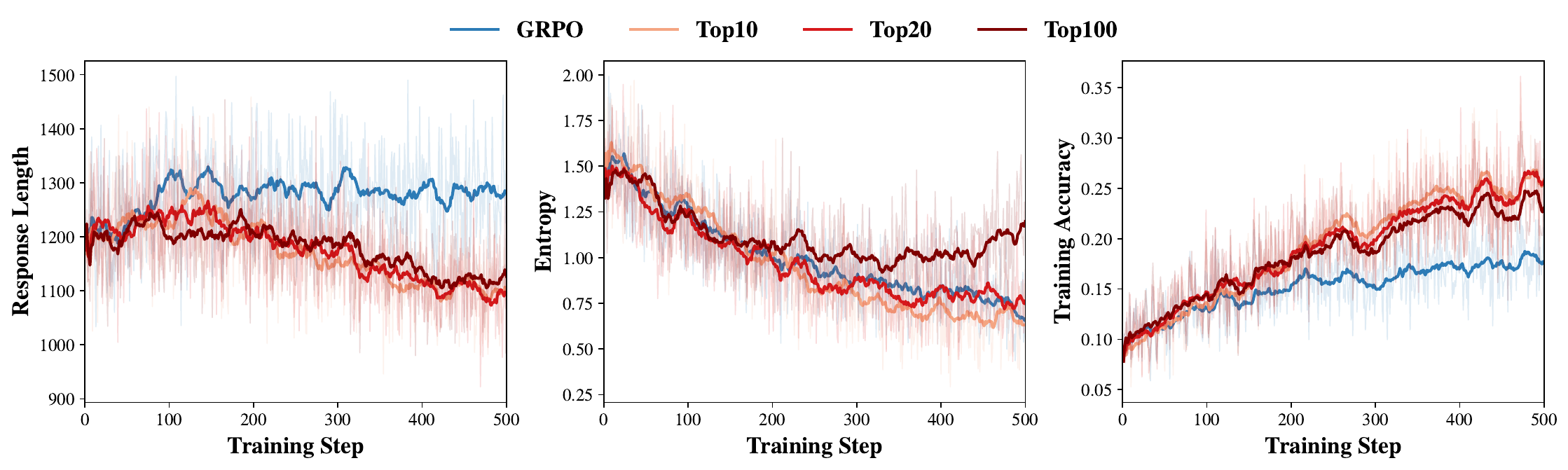}
\caption{Ablation study of top-\(k\) on Qwen3-4B-Base with \(\tau=5.0\). From left to right: response length, entropy, and training accuracy}
\label{fig:topk-4b}
\end{figure}

Table~\ref{tab:topk-ablation} reports the top-\(k\) ablation on Qwen3-1.7B-Base and Qwen3-4B-Base with \(\tau=5.0\) fixed. CCD with \(k=10\) and \(k=20\) performs similarly and both outperform GRPO, while \(k=100\) is slightly worse. Figure~\ref{fig:topk-1.7b} and Figure~\ref{fig:topk-4b} show the response length, entropy, and training accuracy. The three CCD variants behave similarly in the early stage, with response length stable across all \(k\) and consistently lower than GRPO. Entropy decreases steadily for \(k=10\) and \(k=20\), while \(k=100\) keeps a higher and more volatile entropy throughout training. For training accuracy, \(k=10\) and \(k=20\) improve steadily, whereas \(k=100\) begins to drop in the later stage. This suggests that only a small fraction of tokens at each position can actually substitute for the reference and lead to the same correct answer, and \(k=10\) is already sufficient to cover them. Increasing \(k\) to 100 does not help and even harms performance. We thus use \(k=10\) in main experiments.

\section{Ablation Study of Probability Weighting and Contextual Credit Diffusion}
\label{app:ccd_ablation}

To better understand the contributions of the two key components of CCD, namely probability weighting and contextual predictive proximity, we conduct a series of controlled ablation experiments. Specifically, we investigate whether the improvements of CCD arise simply from probability-weighted reference-token optimization, whether distributing credit to multiple candidates is sufficient without proximity information, and whether the direction of proximity-based credit allocation matters.

\paragraph{Experimental Setup.}
We conduct all ablation experiments using Qwen3-4B-Base under the same GRPO training setting as our main experiments. All CCD variants share the same training configuration, group-relative advantage estimation, and candidate selection procedure. We use $K=10$ candidate tokens and set the proximity temperature to $\tau=5$.

At each token position $t$, let $a_t$ denote the sampled reference token, $z_a$ denote the logit of candidate token $a$, and $p_a=\pi_\theta(a\mid s_t)$ denote its probability under the full-vocabulary softmax. We construct the candidate set $\mathcal{T}_t$ using the top-$K$ tokens, always including the sampled reference token.

The CCD proximity coefficient is defined as
\begin{equation}
    \phi_a =
    \exp\left(
        -\frac{|z_a-z_{a_t}|}{\tau}
    \right),
    \qquad \tau=5.
\end{equation}
By construction, the reference token has $\phi_{a_t}=1$, while the coefficients of other candidates decrease as their logit differences from the reference increase.

To isolate the effects of different weighting mechanisms, we express CCD and its ablation variants using a unified surrogate loss at each token position:
\begin{equation}
    \mathcal{L}_t
    =
    -A_t
    \sum_{a\in\mathcal{T}_t}
    \operatorname{sg}[w_a]
    \log\pi_\theta(a\mid s_t),
    \label{eq:ccd_ablation_loss}
\end{equation}
where $A_t$ is the group-relative GRPO advantage, $\operatorname{sg}[\cdot]$ denotes stop-gradient, and $w_a$ represents the candidate-specific weighting coefficient. The candidate weights are detached during optimization, so gradients flow only through the log-probability term. All variants use the same candidate set and differ only in their definitions of $w_a$.

\paragraph{Ablation Variants.}
We consider the following five weighting strategies.

\begin{enumerate}
    \item \textbf{Full CCD.}
    Our proposed method combines probability weighting with proximity-based credit diffusion:
    \begin{equation}
        w_a^{\mathrm{CCD}}=p_a\phi_a.
    \end{equation}
    Each candidate receives a weight determined jointly by its predicted probability and its proximity to the sampled reference token.

    \item \textbf{DFT-RL (Reference-only Probability Weighting).}
    We retain the probability-weighted reference-token objective but remove all non-reference credit diffusion:
    \begin{equation}
        w_a^{\mathrm{DFT\text{-}RL}}
        =
        \begin{cases}
            p_a, & a=a_t,\\
            0, & a\neq a_t.
        \end{cases}
    \end{equation}
    This variant examines whether reference-only probability weighting is sufficient to explain the improvements of CCD.

    \item \textbf{Uniform (Without Proximity Weighting).}
    We remove the proximity coefficient by setting $\phi_a=1$ for every candidate:
    \begin{equation}
        w_a^{\mathrm{Uniform}}=p_a.
    \end{equation}
    This variant retains probability weighting and distributes credit across multiple candidates, but does not distinguish candidates according to their proximity to the reference. Importantly, ``Uniform'' refers to uniform proximity coefficients rather than equal candidate weights: each candidate retains its original full-vocabulary probability $p_a$.

    \item \textbf{w/o Prob (Without Probability Weighting).}
    We retain proximity-based credit diffusion but remove the multiplicative probability weight:
    \begin{equation}
        w_a^{\mathrm{w/o\ Prob}}=\phi_a.
    \end{equation}
    This variant examines whether the proximity coefficient alone is sufficient for effective credit allocation.

    \item \textbf{Inverted (Reversed Proximity Weighting).}
    We reverse the proximity preference among non-reference candidates while preserving the reference-token weight:
    \begin{equation}
        w_a^{\mathrm{Inverted}}=p_a\psi_a,
        \qquad
        \psi_a=
        \begin{cases}
            1, & a=a_t,\\
            1-\phi_a, & a\neq a_t.
        \end{cases}
    \end{equation}
    Unlike CCD, which assigns larger proximity coefficients to candidates closer to the reference, this variant assigns larger proximity factors to more distant non-reference candidates. The probability factor $p_a$ is retained.
\end{enumerate}

These variants separately examine the contributions of reference-only probability weighting, non-reference credit diffusion, probability weighting within diffusion, and the direction of proximity-based credit assignment. Standard GRPO is included as an additional baseline using its original policy optimization objective.

\paragraph{Results.}
Table~\ref{tab:ccd_component_ablation} presents the results across six mathematical reasoning benchmarks.

\begin{table}[t]
    \centering
    \caption{Ablation study of probability weighting and contextual predictive proximity on Qwen3-4B-Base under the GRPO training setting. All scores are reported in percentage points. Avg. denotes the average across the six benchmarks.}
    \label{tab:ccd_component_ablation}
    \resizebox{\linewidth}{!}{
    \begin{tabular}{lccccccc}
        \toprule
        Method & AIME24 & AIME25 & AMC & MATH500 & Minerva & OlympiadBench & Avg. \\
        \midrule
        Initial Model
        & 9.3 & 6.1 & 36.6 & 60.6 & 14.8 & 27.1 & 25.8 \\
        GRPO
        & 10.6 & 13.1 & 40.3 & 74.2 & 17.2 & 30.0 & 30.9 \\
        \midrule
        GRPO + DFT-RL
        & \textbf{13.0} & 10.0 & 40.2 & 74.4 & 13.2 & 33.3 & 30.7 \\
        GRPO + Uniform
        & 6.7 & 6.7 & 32.7 & 48.2 & 3.7 & 18.6 & 19.4 \\
        GRPO + w/o Prob
        & 7.1 & 0.0 & 36.9 & 57.9 & 6.3 & 25.7 & 22.3 \\
        GRPO + Inverted
        & 6.7 & 6.7 & 31.6 & 46.9 & 3.0 & 16.3 & 18.5 \\
        \midrule
        GRPO + CCD (Ours)
        & 11.4 & \textbf{15.2} & \textbf{45.3}
        & \textbf{75.2} & \textbf{21.1}
        & \textbf{34.4} & \textbf{33.8} \\
        \bottomrule
    \end{tabular}
    }
\end{table}

\paragraph{Analysis.}
The results demonstrate that \textbf{both probability weighting and the CCD proximity coefficient are essential for effective training}.

First, removing proximity weighting (Uniform) causes training collapse, reducing the average score to 19.4, substantially below both standard GRPO (30.9) and the initial model (25.8). This shows that simply distributing probability-weighted credit across multiple candidate tokens is insufficient. The proximity coefficient is necessary to distinguish candidates according to their relationship with the sampled reference token.

Second, removing probability weighting (w/o Prob) also leads to training collapse, yielding an average score of 22.3. Despite retaining the original CCD proximity coefficients, this variant performs substantially worse than full CCD (33.8). This demonstrates that proximity information alone is insufficient: candidate probability weighting is also crucial for stable and effective optimization.

Third, reversing the proximity preference (Inverted) produces the lowest average score of 18.5. This result further demonstrates the importance of the direction of credit diffusion: CCD benefits from assigning greater proximity factors to candidates closer to the sampled reference, rather than favoring more distant alternatives.

Finally, DFT-RL avoids the training collapse observed in the other ablations, but achieves an average score of only 30.7, slightly below standard GRPO (30.9) and substantially below full CCD (33.8). Therefore, reference-only probability weighting cannot explain the improvements achieved by CCD.

Overall, these experiments demonstrate that \textbf{the effectiveness of CCD depends on combining probability weighting with proximity-aware credit diffusion}. Neither component alone is sufficient to reproduce the performance of the full method, and reversing the proximity preference leads to severe performance degradation.

\section{Evolution of Logit Gaps and Credit Diffusion During Training}
\label{app:logit_gap_dynamics}

To investigate how CCD's credit diffusion evolves during training, we track the absolute logit differences between non-reference candidate tokens and the reference token, together with the corresponding CCD diffusion coefficients. We conduct this analysis on Qwen3-4B-Base under the same RL and SFT training settings as our main experiments, recording these statistics over the first 500 training steps. All statistics are computed over the non-reference tokens in the top-$k$ candidate set with $k=10$, excluding the reference token itself.

Specifically, we examine the mean absolute logit gap, the 90th-percentile absolute logit gap, and the mean CCD diffusion coefficient. The diffusion coefficient is defined as
\begin{equation}
    \phi(a,s_t)
    =
    \exp\left(
        -\frac{|z_a-z_{a_t^{\mathrm{ref}}}|}{\tau}
    \right).
\end{equation}
These metrics allow us to examine whether logit gaps systematically widen during optimization and whether credit diffusion diminishes toward zero.

\begin{figure}[t]
    \centering
    \includegraphics[width=\linewidth]{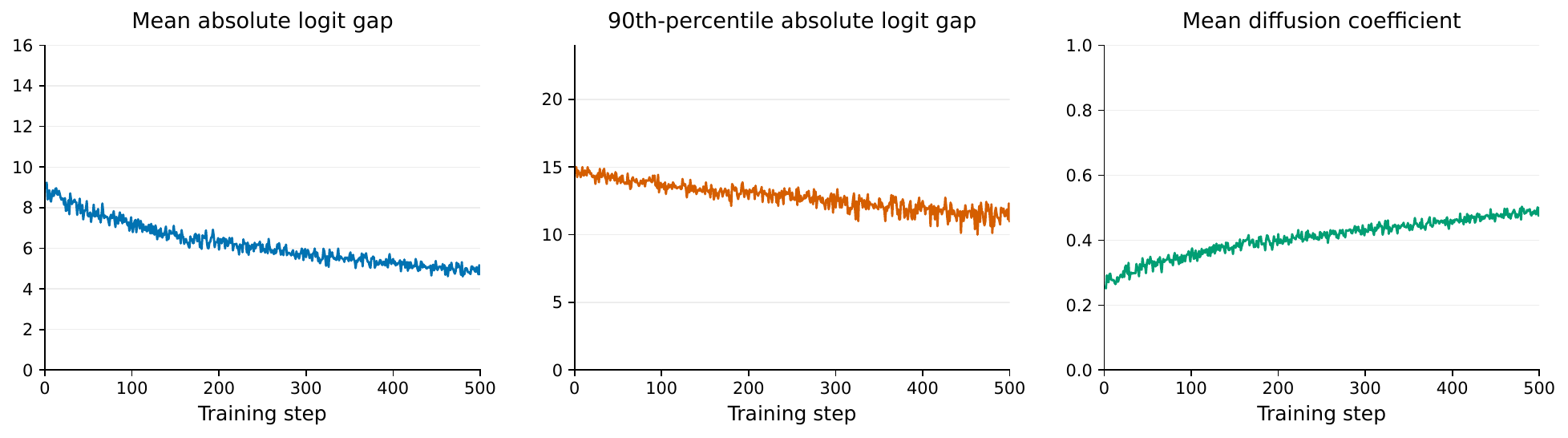}
    \caption{Evolution of logit gaps and CCD diffusion coefficients during the first 500 steps of RL training on Qwen3-4B-Base. From left to right: mean absolute logit gap, 90th-percentile absolute logit gap, and mean diffusion coefficient. Both logit-gap statistics initially decrease before stabilizing, while the mean diffusion coefficient increases and approaches a plateau.}
    \label{fig:rl_logit_gap_dynamics}
\end{figure}

\paragraph{RL Training.}
Figure~\ref{fig:rl_logit_gap_dynamics} presents the evolution of these metrics under the RL setting. Both the mean absolute logit gap and its 90th percentile decrease during the early stages of training and gradually stabilize. Meanwhile, the mean diffusion coefficient increases from approximately 0.28 to 0.49 before approaching a plateau. These results indicate that credit diffusion does not vanish during RL training; instead, it becomes stronger initially and subsequently stabilizes.

\begin{figure}[t]
    \centering
    \includegraphics[width=\linewidth]{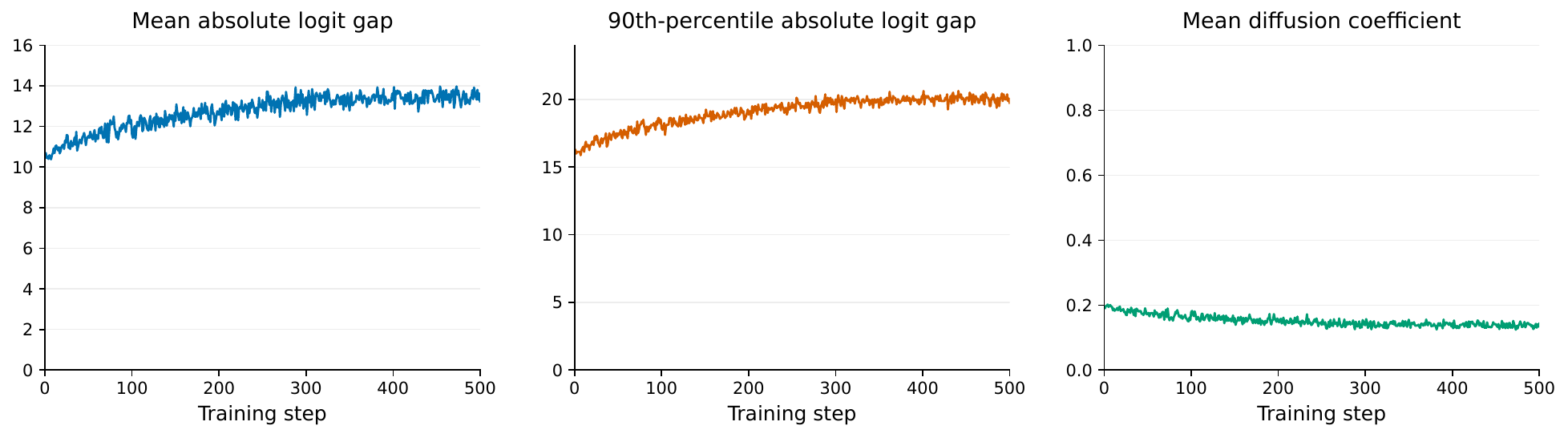}
    \caption{Evolution of logit gaps and CCD diffusion coefficients during the first 500 steps of SFT training on Qwen3-4B-Base. From left to right: mean absolute logit gap, 90th-percentile absolute logit gap, and mean diffusion coefficient. Both logit-gap statistics initially increase before stabilizing, while the mean diffusion coefficient decreases and approaches a nonzero plateau.}
    \label{fig:sft_logit_gap_dynamics}
\end{figure}

\paragraph{SFT Training.}
Figure~\ref{fig:sft_logit_gap_dynamics} shows the corresponding results under the SFT setting. In contrast to RL, both the mean absolute logit gap and its 90th percentile increase during the early stages of training before gradually stabilizing. Correspondingly, the mean diffusion coefficient decreases from approximately 0.20 to 0.14 and then approaches a stable level. Although SFT exhibits a distribution-sharpening tendency, the diffusion coefficient does not continuously decay toward zero but instead stabilizes at a nonzero value.

These results reveal distinct credit-diffusion dynamics under RL and SFT. In RL, logit gaps initially decrease while diffusion coefficients increase, whereas SFT exhibits the opposite trend. Importantly, \textbf{both settings eventually exhibit relatively stable logit gaps and diffusion coefficients}, rather than continuously diverging or decaying.

\section{Pass@k Analysis}
\label{app:passk_analysis}

To further investigate how CCD affects the probability of generating successful reasoning trajectories, we conduct additional Pass@k experiments under the Qwen3-4B-Base + GRPO setting. For each problem, we sample 128 responses and compute Pass@k using the unbiased estimator for $k\in\{1,2,4,8,16,32,64,128\}$. We compare the initial model, GRPO, and GRPO+CCD across six mathematical reasoning benchmarks.

\begin{figure}[t]
    \centering
    \includegraphics[width=\linewidth]{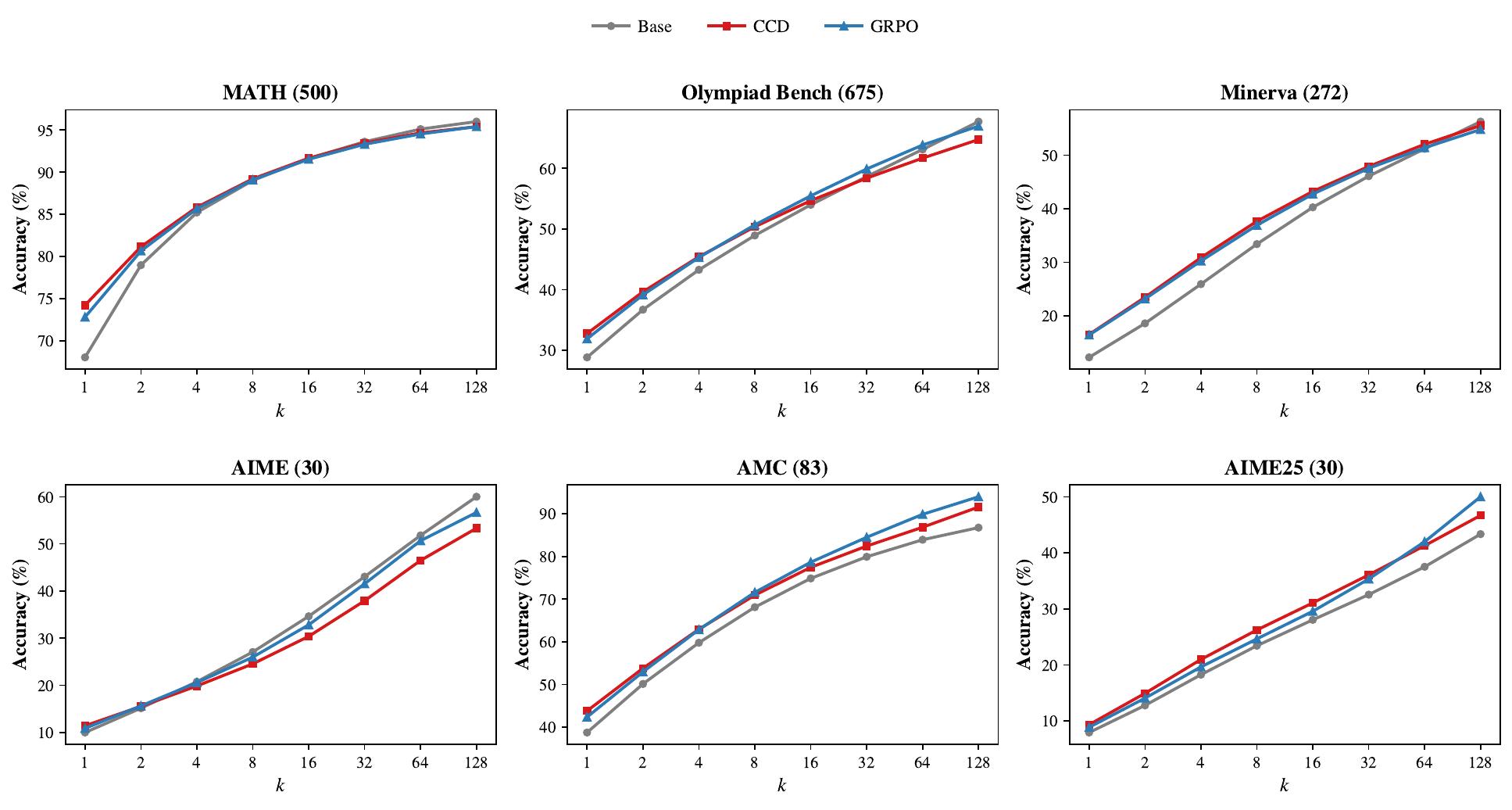}
    \caption{Pass@k curves of the initial Qwen3-4B-Base model, GRPO, and GRPO+CCD across six mathematical reasoning benchmarks. Each problem is evaluated using 128 sampled responses and the unbiased Pass@k estimator.}
    \label{fig:ccd_passk}
\end{figure}

\begin{table}[t]
    \centering
    \caption{Pass@k results (\%) on six mathematical reasoning benchmarks. The final block reports the macro-average across benchmarks.}
    \label{tab:ccd_passk}
    \renewcommand{\arraystretch}{1.15}
    \resizebox{\textwidth}{!}{%
    \begin{tabular}{llcccccccc}
        \toprule
        Benchmark & Method & Pass@1 & Pass@2 & Pass@4 & Pass@8 & Pass@16 & Pass@32 & Pass@64 & Pass@128 \\
        \midrule
        \multirow{3}{*}{MATH500}
        & Base & 68.03 & 78.97 & 85.22 & 89.02 & 91.63 & 93.61 & 95.11 & 96.00 \\
        & GRPO & 72.81 & 80.66 & 85.66 & 89.09 & 91.53 & 93.31 & 94.53 & 95.40 \\
        & GRPO+CCD & 74.22 & 81.15 & 85.84 & 89.21 & 91.66 & 93.47 & 94.66 & 95.40 \\
        \midrule
        \multirow{3}{*}{OlympiadBench}
        & Base & 28.85 & 36.71 & 43.28 & 48.94 & 53.99 & 58.64 & 63.11 & 67.70 \\
        & GRPO & 31.91 & 39.15 & 45.31 & 50.68 & 55.47 & 59.89 & 63.84 & 66.96 \\
        & GRPO+CCD & 33.78 & 40.16 & 45.43 & 50.38 & 54.67 & 58.38 & 61.68 & 64.74 \\
        \midrule
        \multirow{3}{*}{Minerva}
        & Base & 12.23 & 18.58 & 25.91 & 33.38 & 40.25 & 46.06 & 51.18 & 56.25 \\
        & GRPO & 16.41 & 23.15 & 30.23 & 36.90 & 42.72 & 47.53 & 51.37 & 54.78 \\
        & GRPO+CCD & 18.50 & 24.45 & 31.35 & 37.64 & 43.22 & 47.88 & 52.02 & 55.51 \\
        \midrule
        \multirow{3}{*}{AIME24}
        & Base & 10.00 & 15.16 & 20.77 & 27.08 & 34.65 & 43.05 & 51.80 & 60.00 \\
        & GRPO & 10.89 & 15.65 & 20.58 & 25.99 & 32.84 & 41.54 & 50.67 & 56.67 \\
        & GRPO+CCD & 12.43 & 16.05 & 20.07 & 24.56 & 30.39 & 37.95 & 46.49 & 53.33 \\
        \midrule
        \multirow{3}{*}{AMC}
        & Base & 38.77 & 50.15 & 59.80 & 68.12 & 74.86 & 79.92 & 83.91 & 86.75 \\
        & GRPO & 42.39 & 52.97 & 62.86 & 71.59 & 78.65 & 84.49 & 89.86 & 93.98 \\
        & GRPO+CCD & 44.83 & 54.31 & 63.15 & 70.94 & 77.45 & 82.43 & 86.84 & 91.57 \\
        \midrule
        \multirow{3}{*}{AIME25}
        & Base & 7.92 & 12.76 & 18.24 & 23.41 & 28.03 & 32.53 & 37.50 & 43.33 \\
        & GRPO & 8.85 & 14.06 & 19.63 & 24.63 & 29.56 & 35.32 & 41.98 & 50.00 \\
        & GRPO+CCD & 10.32 & 15.42 & 21.16 & 26.22 & 31.06 & 36.05 & 41.27 & 46.67 \\
        \midrule
        \multirow{3}{*}{\textbf{Macro Avg.}}
        & Base & 27.63 & 35.39 & 42.20 & 48.32 & 53.90 & 58.97 & 63.77 & 68.34 \\
        & GRPO & 30.54 & 37.61 & 44.04 & 49.81 & \textbf{55.13} & \textbf{60.35} & \textbf{65.38} & \textbf{69.63} \\
        & GRPO+CCD & \textbf{32.35} & \textbf{38.59} & \textbf{44.50} & \textbf{49.83} & 54.74 & 59.36 & 63.83 & 67.87 \\
        \bottomrule
    \end{tabular}%
    }
\end{table}

\paragraph{Analysis.}
As shown in Figure~\ref{fig:ccd_passk} and Table~\ref{tab:ccd_passk}, \textbf{CCD is more effective than GRPO at translating existing Pass@k potential into higher Pass@1 performance}. GRPO+CCD improves the macro-average Pass@1 from 30.54 to 32.35, an improvement of 1.80 percentage points. Its advantage gradually diminishes as $k$ increases and reverses at larger sampling budgets.

\textbf{These observations are consistent with the core motivation of CCD.} By diffusing credit to alternative token choices that may lead to successful reasoning paths, CCD helps the model capture and reinforce these alternatives, increasing their probability of being sampled. Consequently, CCD improves single-sample success rates rather than necessarily expanding the set of problems solvable with a large sampling budget.

\section{Comparing with On-Policy Distillation}

Within the next-token decision framework, OPD assigns a token-level reward equal to the log-ratio of teacher and student probabilities:
\[
r_{\text{OPD}}(a, s_t) = \log \frac{\pi_{\text{teacher}}(a \mid s_t)}{\pi_\theta(a \mid s_t)}.
\]
This requires an additional teacher model to provide the reference distribution. In contrast, CCD assigns a reward based on the contextual interchangeability to the reference token.

We empirically compare CCD against On-Policy Distillation (OPD). Following the setup in prior work, we use Qwen3-4B-Base as the teacher model and Qwen3-1.7B-Base as the student model \citep{li2026rethinking}. The teacher is first fine-tuned with GRPO on the DAPO-MATH-17K dataset for 3 epochs (660 steps). CCD trains the student model directly with CCD under the same GRPO framework, without any teacher involvement. Table~\ref{tab:opd-comparison} reports the results.

We stress that this comparison is not intended to show that CCD is superior to OPD. The effectiveness of OPD can vary substantially with the choice of teacher, including the teacher's capacity, quality, and degree of compatibility with the student. Our purpose here is instead to examine whether CCD, which requires no external teacher, can serve as a practical and competitive alternative.

\begin{table}[t]
\centering
\caption{Comparison with On-Policy Distillation (OPD) on Qwen3-1.7B using Qwen3-4B as teacher.}
\label{tab:opd-comparison}
\resizebox{\textwidth}{!}{
\begin{tabular}{l|ccccccc}
\hline
\textbf{Method} & \textbf{AIME24} & \textbf{AIME25} & \textbf{AMC} & \textbf{MATH500} & \textbf{Minerva} & \textbf{Olympiad} \\
\hline
Qwen3-1.7B-Base (Student)& 4.1 & 1.7 & 23.2 & 48.9 & 8.9 & 17.1\\
Qwen3-4B-Base-GRPO (Teacher) & 10.6 & 13.1 & 40.3 & 74.2 & 17.2 & 30.0  \\
OPD  & 7.7 & 3.3 & 26.4 & 61.9 & 12.0 & 22.6  \\
GRPO+CCD & 14.0 & 4.2 & 28.9 & 64.7 & 14.6 & 23.5 \\
\hline
\end{tabular}
}
\end{table}

\section{Implementation Details} \label{app:implementation_detail}
\subsection{Hyperparameters}
\label{app:hyperparameters}

We provide the detailed hyperparameter configurations used in our experiments in Table~\ref{tab:hyperparameters}. All models are trained using the \textbf{Verl}~\citep{verl} framework with the settings specified below.

\begin{table}[H]
    \centering
    \caption{Hyperparameter settings.}
    \label{tab:hyperparameters}
    \vspace{5pt}
    \begin{tabular}{l|c}
        \toprule
        \textbf{Hyperparameter} & \textbf{Value} \\
        \midrule
        Learning Rate & 1e-6 \\
        Train Batch Size & 256 \\
        PPO Mini-Batch Size & 256 \\
        Max Response Length & 8192 \\
        Max Prompt Length & 1024 \\
        Rollout Temperature & 1.0 \\
        Evaluation Temperature & 0.7 \\
        Evaluation Top-$p$ & 0.95 \\
        \bottomrule
    \end{tabular}
\end{table}

\subsection{Baseline Details} \label{app:baselines}
For SFT experiments, we compare against the following baselines:
\begin{itemize}
    \item \textbf{SFT}: Standard supervised fine-tuning with cross-entropy loss.
    \item \textbf{DFT} (Dynamic Fine-Tuning)~\citep{wu2025generalization}: A token-level RL objective that assigns reward 1 to the reference token and 0 to all others. DFT introduces no additional hyperparameters; it multiplies the cross-entropy loss at each token by the model's own prediction probability.
    \item \textbf{EAFT} (Entropy-Adaptive Fine-Tuning)~\citep{diao2026entropy}: A method that reweights SFT objectives with token probabilities. We set the top-\(K\) entropy to \(K=20\) with a normalization factor of \(\ln(20)\approx 3.0\), following the original paper.
    \item \textbf{Label Smoothing}~\citep{szegedy2016rethinking}: A regularization technique that smooths the one-hot label distribution. We set the smoothing factor to \(\epsilon = 0.1\).
\end{itemize}

\section{Case Study}\label{app:case_study}
% \begin{figure}[t]
% \centering
% \includegraphics[width=\textwidth]{figs/rl_example.pdf}
% \caption{Reward distribution at a single token position in an RL example. The reference token is the action sampled from the model's rollout, marked with `>>` and `<<` (highlighted in yellow).}
% \label{fig:rl-case}
% \end{figure}

% \begin{figure}[t]
% \centering
% \includegraphics[width=\textwidth]{figs/sft_example.pdf}
% \caption{Reward distribution at a single token position in an SFT example. The reference token is the ground-truth token from the dataset, marked with `>>' and `<<' (highlighted in yellow)}
% \label{fig:sft-case}
% \end{figure}

\begin{figure}[h]
\centering
\includegraphics[width=\textwidth]{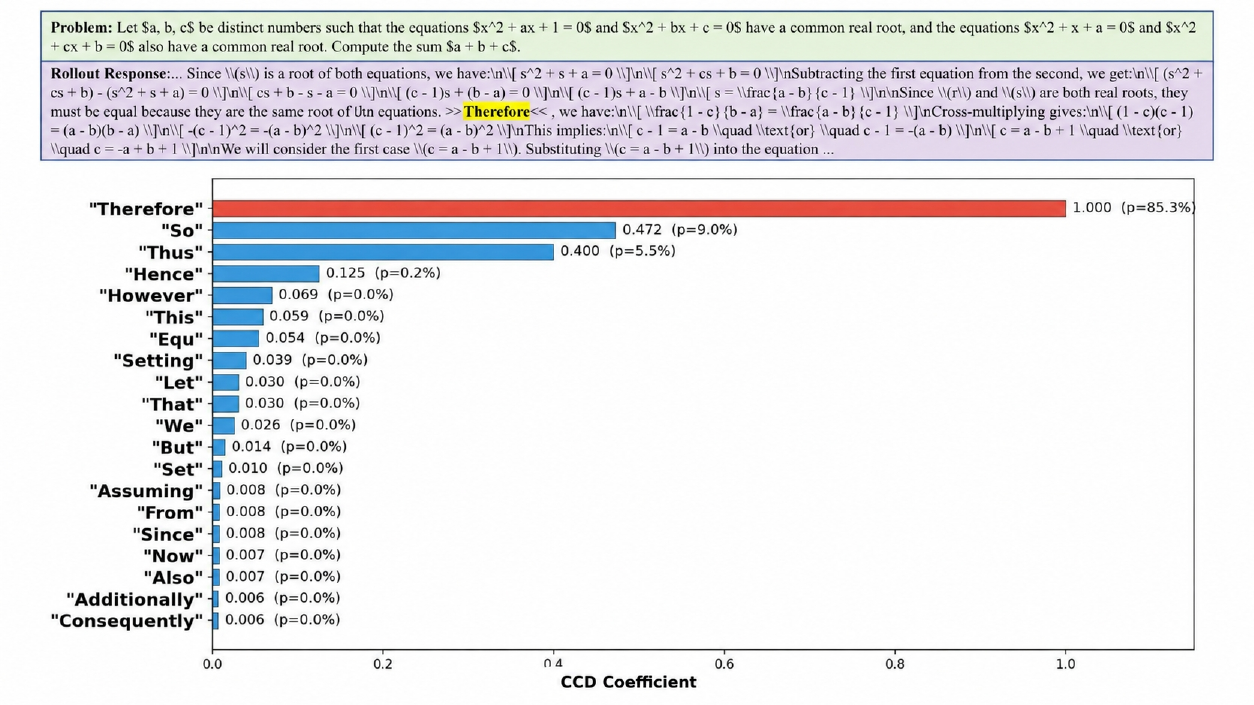}
\caption{CCD coefficient distribution at a single token position in an RL example. The reference token is the action sampled from the model's rollout, marked with `>>` and `<<` (highlighted in yellow).}
\label{fig:rl-case}
\end{figure}

\begin{figure}[h]
\centering
\includegraphics[width=\textwidth]{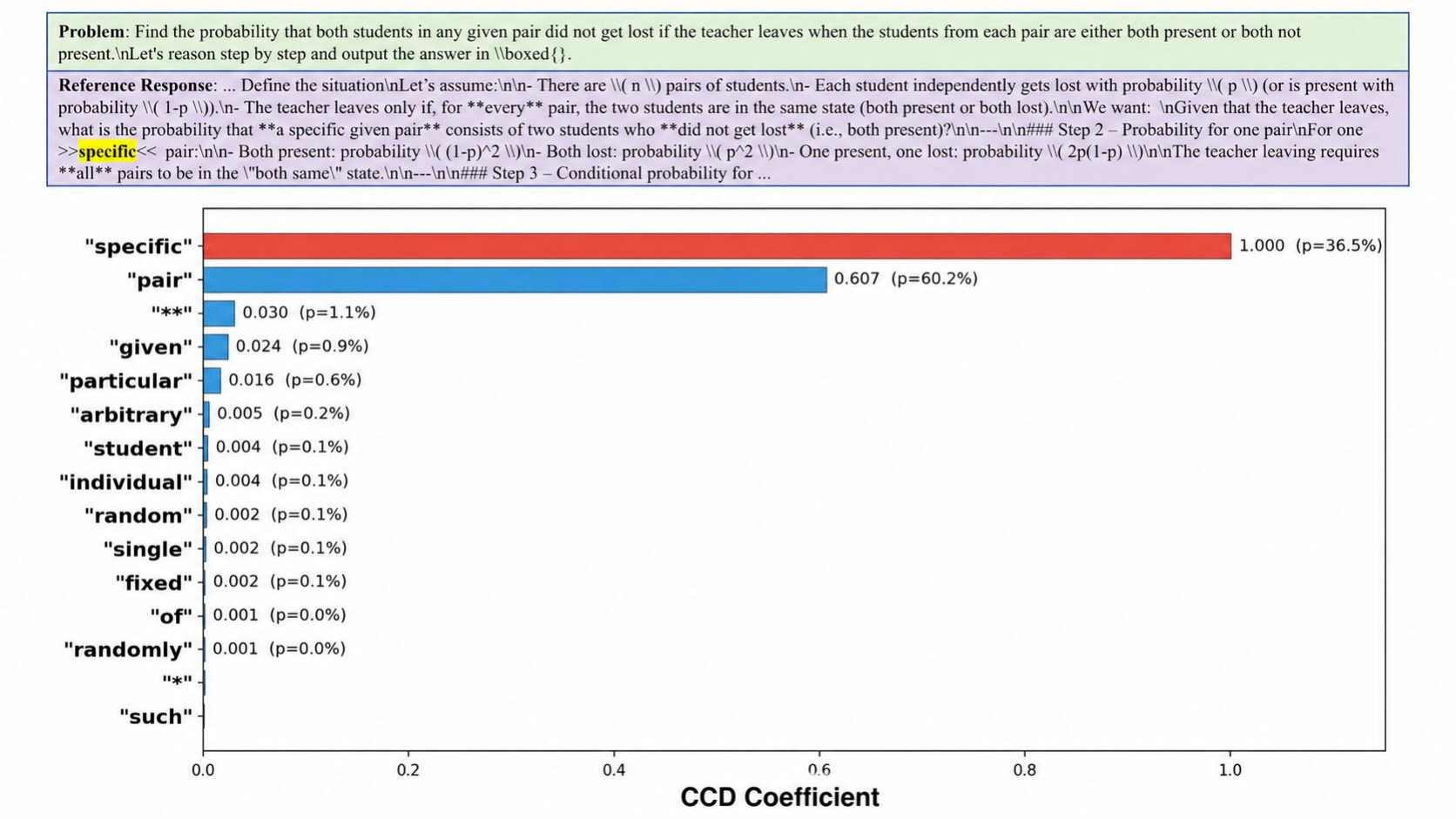}
\caption{CCD coefficient at a single token position in an SFT example. The reference token is the ground-truth token from the dataset, marked with `>>' and `<<' (highlighted in yellow)}
\label{fig:sft-case}
\end{figure}

We present two qualitative examples to illustrate how CCD distributes rewards across the vocabulary in practice. Figure~\ref{fig:rl-case} shows an RL example, and Figure~\ref{fig:sft-case} shows an SFT example.

\paragraph{RL Example.}
In the RL case (Figure~\ref{fig:rl-case}), the reference token is ``Therefore'' at a step where the model is about to draw a conclusion. CCD assigns the highest CCD coefficients to ``So'' (0.472), ``Thus'' (0.400), and ``Hence'' (0.125), all of which are logical connectives that can substitute for ``Therefore'' without changing the meaning of the reasoning step. In contrast, tokens such as ``However'', ``This'', and ``Equ'' receive very low CCD coefficients, because they cannot serve the same logical role in this context. This demonstrates that the CCD coefficient captures the semantic interchangeability of tokens under the current context.

\paragraph{SFT Example.}
In the SFT case (Figure~\ref{fig:sft-case}), the reference token is ``specific'' in the phrase ``a specific given pair''. CCD assigns a high CCD coefficient to ``pair'' (0.607), suggesting that the model considers ``pair'' to be a compatible continuation with the reference token in this local context. Other near-synonyms such as ``given'', ``particular'', and ``arbitrary'' also receive non-zero CCD coefficients, while unrelated tokens such as ``student'', ``individual'', and ``random'' receive near-zero CCD coefficients. This example shows that CCD assigns higher coefficients to tokens that are semantically compatible with the reference, even when they are not exactly the same word.

Together, these examples confirm that tokens with high CCD coefficients are genuinely substitutable for the reference token in the given context. They also align with our quantitative substitution experiment, which shows that replacing the reference with a high-coefficient candidate preserves the final answer in most cases.

\end{document}